\documentclass{article}

\usepackage{iclr2027_conference,times}

\usepackage{amsmath,amsfonts,bm}

\def\eqref#1{equation~\ref{#1}}

\def\1{\bm{1}}

\DeclareMathAlphabet{\mathsfit}{\encodingdefault}{\sfdefault}{m}{sl}
\SetMathAlphabet{\mathsfit}{bold}{\encodingdefault}{\sfdefault}{bx}{n}

\usepackage{hyperref}
\usepackage{url}
\usepackage{booktabs}
\usepackage{multirow}
\usepackage{tikz}
\usepackage{pgfplots}
\usepackage{xcolor}
\usepackage[table]{xcolor}
\pgfplotsset{compat=1.18}
\usepackage{comment}
\usepackage{wrapfig}
\usepackage{tabularx}
\usepackage{tikz}
\usepackage{graphicx}
\usepackage{pgfplots}
\usepackage{caption}
\usetikzlibrary{patterns}
\definecolor{questionBlue}{RGB}{235,244,252}
\title{A Token Rendering Perspective \\ on  Large  Language Model Unlearning}

\iclrfinalcopy

\author{
Hui Zhang$^{1}$,
Wenxing Chen$^{2}$,
Xiaojing Chen$^{2}$,
Ming Jin$^{1}$, 
Aming Wu$^{1}$,
Wan Jiang$^{1}$,
Richang Hong$^{1}$ \\
$^{1}$Hefei University of Technology \\
$^{2}$Anhui University
}

\usepackage{amsthm}

\newtheorem{definition}{Definition}
\newtheorem{proposition}{Proposition}
\newtheorem{corollary}[proposition]{Corollary}

\usepackage[table]{xcolor}
\definecolor{basebg}{HTML}{F2F2F2}
\definecolor{oursbg}{HTML}{F1EBFA}    
\definecolor{gainpurple}{HTML}{75539B}

\begin{document}
\pagestyle{plain}
\maketitle

\begin{figure}[htbp]
\centering
    \includegraphics[width=1.\linewidth]{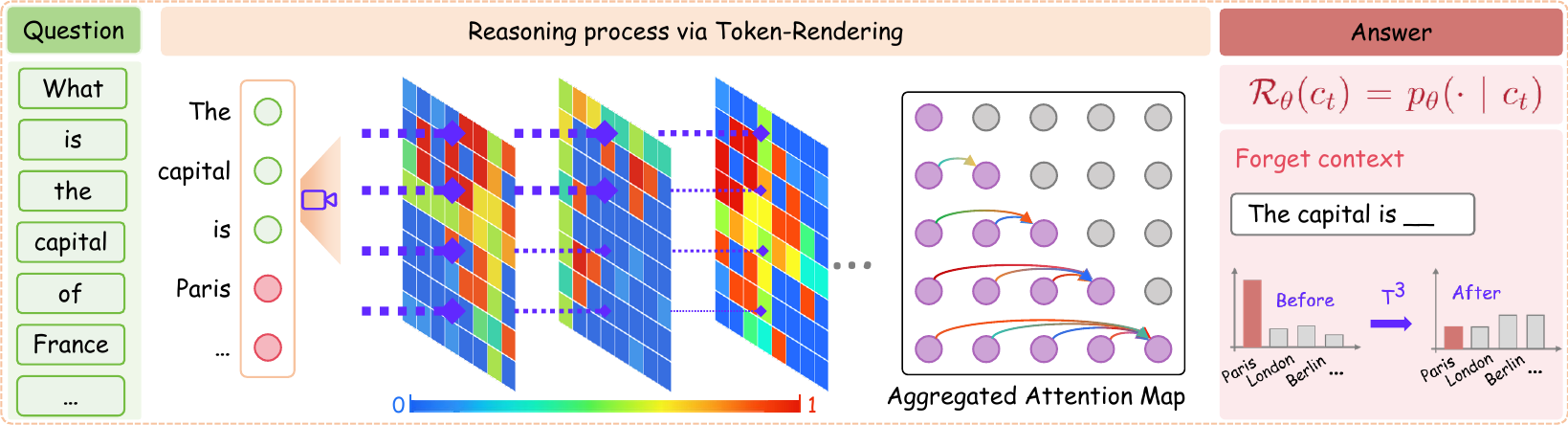}
\caption{Overview of T$^3$-Unlearning under the Token Rendering perspective.
Given an input question, autoregressive generation is modeled as a dynamic rendering process where contextual information penetrates and accumulates across intermediate multi-head attention layers. By modulating internal token-to-token relation transmittance, $T^3$-Unlearning explicitly regulates how contextual cues contribute to target token rendering. As a result, the intervention aims to reduce the generation probability of target answers (e.g., “Paris”) in forget contexts while limiting changes to model behavior on retained data.}
\label{fig:overview}
\end{figure}

\begin{abstract}
LLM unlearning seeks to remove targeted knowledge without disrupting retained capabilities.  
We argue that many existing output-based methods control which predictions to suppress without explicitly parameterizing the contextual relations involved in producing them. 
We therefore introduce a token rendering perspective, which views autoregressive generation as a hierarchical rendering process in which contextual information is transmitted through attention-mediated token relations and progressively rendered into next-token probabilities. 
 This perspective provides a common first-order characterization of several representative unlearning objectives as forms of target-token renderability control, highlighting that these objectives do not explicitly parameterize the underlying token relations. 
 Based on this view, we propose \textbf{$T^3$-Unlearning}, which freezes the base LLM and explicitly tunes the renderability of token-token relations. We estimate the sensitivity of semantic relations to forget and retain rendering, attenuate forget-sensitive relations, and constrain changes to retain-sensitive ones. 
Specifically, we parameterize relation transmittance over semantic token clusters and share the relation-depth matrix across attention layers and heads.
 Experiments on TOFU and WMDP across multiple LLMs and forgetting ratios demonstrate that $T^3$-Unlearning achieves competitive forgetting--utility trade-offs under the evaluated settings. Code will be released upon acceptance.
\end{abstract}

\section{Introduction}

Large language models (LLMs) have achieved remarkable success across diverse natural language tasks, largely owing to their vast parameters that memorize extensive world knowledge~\citep{wang2023grammar,geng2024large}.
However, this capacity for deep memorization raises critical challenges regarding data privacy, copyright compliance, and safety risks, such as the accidental exposure of personally identifiable information (PII) or hazardous domain knowledge~\citep{wang2025privacy}.
Retraining from scratch without the designated data provides a reference for unlearning, but its substantial computational cost can limit its feasibility for LLMs.
In response, LLM unlearning has emerged as a crucial paradigm, aiming to erase targeted knowledge while preserving general model utility and reasoning capabilities on retained domains~\citep{liu2025rethinking,zuo2026federated}.


Despite recent progress, existing unlearning methods have progressively improved the selectivity of forgetting, evolving from sequence-level objectives~\citep{jang2023knowledge,fan2026simplicity} to token-aware weighting~\citep{wang2025rethinking,yang2025exploring}, distribution- or retain-aware objectives~\citep{dong2025undial,wang2025llm,koh2026forget,yuce2026learning}, and internal interventions on representations, parameters, or attention~\citep{pmlr-v235-li24bc,jia2024wagle,ashuach2026crisp,tan2026wisdom,zare2026attention}. Yet these methods primarily determine \emph{what} to suppress or \emph{where} to intervene, while providing limited control over \emph{how} contextual information propagates through the relations that jointly support forget and retain predictions. This limitation is important because suppressing a target prediction under a specific context does not necessarily disrupt the contextual pathways through which the same knowledge can be rendered under semantically equivalent or rephrased contexts. For example, reducing the probability of generating \textit{``Paris''} for \textit{``What is the capital of France?''} may leave overlapping contextual relations available when the model is queried with \textit{``Which city serves as the capital of France?''}. Conversely, indiscriminately suppressing relations that contribute to the target prediction may also interfere with retained predictions when these relations are shared, potentially leading to noticeable utility degradation~\citep{tan2026wisdom, gu2026unlearners}.

To better understand this gap, 
we establish a formal \emph{token-rendering perspective} to 
analyze autoregressive generation and unlearning dynamics. 
Inspired by the strength of volume rendering~\citep{max2002optical,mildenhall2021nerf,zhan2025larender} in modeling continuous accumulation and tracing information propagation along rendering paths, 
we formalize token prediction as a model-dependent mapping $\mathcal{R}_\theta$ from contextual inputs to next-token probability distributions, decomposing generation into relation-level information transmission and layer-wise accumulation. 
Quantifying the generation propensity via token renderability 
, our formulation shifts the focus of unlearning from directly suppressing target-token predictions to controlling the internal relational dynamics through which contextual information contributes to their rendering across diverse contexts.
Through this lens, we derive a unified first-order characterization of representative output-level unlearning objectives. 
Specifically, our theoretical analysis reveals that existing loss functions reweight target-token optimization signals 
while leaving the implicit rendering couplings 
unmonitored, acting as degenerate approximations of full rendering control. 
Therefore, a promising direction is to intervene directly at the internal transmission bottleneck by regulating how contextual representations propagate through multi-head attention mechanisms.

Motivated by this analysis, we introduce \textbf{$T^3$-Unlearning}, short for \underline{T}oken-Relation \underline{T}ransmittance \underline{T}uning (Figure~\ref{fig:overview}), which intervenes in the internal information transmission process rather than directly modifying model parameters or final logits. 
Specifically, we introduce a shared relation-transmittance matrix into the attention mechanism of a frozen LLM to regulate how contextual information is transmitted through token relations. To make this relation space compact and semantically meaningful, we parameterize the relation transmittance at the semantic-cluster level, where each pair of semantic clusters is associated with a shared optical-depth parameter. 
We then quantify, at the original model, how changing each relation affects forget-target and retained-token rendering, yielding complementary forget and retain sensitivities that characterize its potential forgetting benefit and retention risk, respectively. 
Based on these signals, we fix the estimated sensitivities and optimize only the relation parameters with a first-order objective that increases the optical depth of relations highly sensitive to forget-target rendering while penalizing changes to relations that strongly affect retained rendering. 
The resulting relation matrix is shared across attention layers and heads and converted into transmittance for inference, enabling $T^3$-Unlearning to selectively attenuate the contextual pathways supporting forgotten knowledge while keeping the underlying LLM parameters fixed and mitigating interference with retained knowledge.


Our contributions are threefold. 
First, we propose a novel token-rendering perspective that unifies the first-order analysis of representative output-based unlearning objectives.
Second, we instantiate this perspective as $T^3$-Unlearning, a relation-level unlearning method that explicitly tunes internal token-token relation transmittance by balancing forget-sensitive attenuation and retain-sensitive preservation.
Third, extensive evaluations on TOFU and WMDP benchmarks across multiple LLM architectures demonstrate that $T^3$-Unlearning achieves competitive performance in balancing unlearning robustness and utility preservation, complemented by comprehensive robustness evaluations
covering relearning, membership inference, and continual unlearning.

\section{Related Work}
\label{sec:related_work}

\subsection{LLM Unlearning}

LLM unlearning aims to suppress designated information while preserving useful capabilities. 
Gradient Ascent (GA) directly increases the negative log-likelihood of forget responses~\citep{jang2023knowledge}, providing a simple formulation for suppressing target knowledge.
However, its uniform treatment of forget tokens can impose excessive pressure on already-suppressed predictions. 
SimNPO alleviates the reliance on a reference model by adopting a length-normalized sequence-level objective~\citep{fan2026simplicity}, but still applies forgetting pressure at the sequence level. 
WGA further introduces confidence-dependent token weighting to allocate forgetting pressure more selectively~\citep{wang2025rethinking}. 
SatImp subsequently combines token saturation and importance to refine this allocation according to both the current forgetting state and token contribution~\citep{yang2025exploring}. 
Other recent methods similarly explore distribution-level targets~\citep{dong2025undial,wang2025llm}, entropy-based weighting~\citep{koh2026forget}, or retain-aware token importance~\citep{yuce2026learning}.
Beyond output-level objectives, internal interventions provide more direct control over model representations and computation. RMU redirects forget representations~\citep{pmlr-v235-li24bc}, while WAGLE and CRISP target attribution-guided parameters or salient features~\citep{jia2024wagle,ashuach2026crisp}. AS and ASU further intervene in attention behavior to alter contextual information processing~\citep{tan2026wisdom,zare2026attention}.

Collectively, these approaches make forgetting increasingly selective by refining either the objective, the token-level weighting, or the internal intervention target. Yet they primarily specify \emph{where} forgetting pressure is applied, leaving open \emph{how} this pressure propagates through contextual relations that may jointly support forget and retain predictions. Addressing this question requires connecting the unlearning objective to the relations through which its effects are rendered and propagated.

\subsection{Progress and the Overlooked Role of Token Relations}
Recent advances improve selective forgetting through token weighting, internal interventions, and retain regularization. However, a shared contextual relation can support both unwanted and useful predictions, making its treatment difficult to infer from token importance alone.

The less explored issue is how to connect objective design and relation-mediated effects within a common account of unlearning. Existing gradient-interaction analysis already characterizes how unlearning updates affect forget and retain behavior~\citep{wang2025rethinking}. Attention-flow studies likewise show why individual attention weights provide an incomplete picture of information propagation across layers~\citep{abnar2020quantifying}. Our token-rendering framework builds on these insights by giving a unified first-order characterization of representative objectives, including GA, SimNPO, WGA, and SatImp. It separates objective-dependent weighting from model-dependent rendering couplings: the former specifies how strongly predictions are discouraged, while the latter determines how an update affects other predictions. This distinction connects different optimization rules without equating their objectives.

This perspective motivates explicit relation-level intervention. Whereas AS and ASU modify attention through shifting or smoothing, $T^3$-Unlearning introduces shared attention biases indexed by token-cluster pairs, using forget and retain sensitivities to guide attenuation while limiting interference with retained predictions.
\section{LLM Unlearning through a Token-Rendering Perspective}
\label{sec:transmissivity}

LLM unlearning aims to remove specified knowledge while preserving
model behavior on non-targeted data
~\citep{zare2026attention, tan2026less}. 
Existing formulations characterize the desired unlearning behavior
but do not explicitly describe how target knowledge is expressed
during generation.
A forget sample may contain both target-specific associations
and linguistic structures useful to retained knowledge~\citep{hu2025blurbenchmarkllmunlearning}. 
Treating an autoregressive response as an indivisible target
thus obscures the forget--retain distinction.
We introduce token rendering to connect the unlearning objective
with the process through which output distributions are formed.

\subsection{A Theory of Token Rendering}
\label{sec:token_rendering}

Given a tokenized prompt $q=(q_1,\ldots,q_N)$ and a response
$a=(a_1,\ldots,a_T)$, an autoregressive LLMs parameterized
by $\theta$ defines the conditional response probability as
$
p_\theta(a\mid q)
=
\prod_{t=1}^{T}
p_\theta(a_t\mid q,a_{<t}),
\label{eq:autoregressive_factorization}
$
where $a_{<t}=(a_1,\ldots,a_{t-1})$ denotes the response prefix
preceding the $t$-th generation step.

Rather than treating generation solely as sequence-level prediction,
we examine each decoding step as a token-rendering process. 
At step $t$, the model maps the context $(q,a_{<t})$ through its
internal representations to a probability distribution over the next
token. This perspective enables us to analyze not only the
token distribution but also the internal components involved in its
formation.

\begin{definition}[Token Rendering]
\label{def:token_rendering}
Let $c_t=(q,a_{<t})$ denote the context at generation step $t$.
Token rendering is the model-dependent mapping
$\mathcal{R}_{\theta}:\mathcal{C}\rightarrow\Delta(\mathcal{V})$,
where $\mathcal{R}_{\theta}(c_t)=p_{\theta}(\cdot\mid c_t)$,
$\mathcal{C}$ is the context space, $\mathcal{V}$ is the
vocabulary, and $\Delta(\mathcal{V})$ denotes the set of probability
distributions over $\mathcal{V}$.
\end{definition}

Token rendering is realized through a hierarchy of Transformer layers,
where self-attention establishes contextual token relations
and progressively integrates information for next-token prediction
\citep{vaswani2017attention}.
Given the input representation $\mathbf H_t^0$ of context $c_t$, the
model computes
$\mathbf H_t^l=\mathcal F_{\theta^l}^l(\mathbf H_t^{l-1})$ for
$l=1,\ldots,L$, where $\mathcal F_{\theta^l}^l$ denotes the $l$-th
Transformer layer parameterized by $\theta^l$. Within each layer,
self-attention establishes relations among contextual tokens and
aggregates their value representations. Let
$\mathbf Q_t^l=\mathbf H_t^{l-1}\mathbf W_Q^l$,
$\mathbf K_t^l=\mathbf H_t^{l-1}\mathbf W_K^l$, and
$\mathbf V_t^l=\mathbf H_t^{l-1}\mathbf W_V^l$. The attention matrix
is computed as
\begin{equation}
\mathbf A_t^l
=
\operatorname{softmax}
\left(
\frac{\mathbf Q_t^l(\mathbf K_t^l)^\top}{\sqrt{d_k}}
\right),
\label{eq:relational_rendering}
\end{equation}
where $\mathbf A_t^l$ determines how the value representations
$\mathbf V_t^l$ are aggregated. Through successive Transformer layers,
the contextual information is progressively integrated into the final
hidden state $\mathbf h_{\theta,t}^L$ at the current generation
position. This state is projected onto the vocabulary, completing the
token-rendering process as
$\mathcal R_\theta(c_t)
=\operatorname{softmax}(\mathbf W_o\mathbf h_{\theta,t}^L)$. To quantify the likelihood of target outputs under token rendering,
we define renderability at both token and sequence levels.

\begin{definition}[Renderability]
\label{def:renderability}
The renderability of a candidate token $v$ under context
$c_t=(q,a_{<t})$ is defined as
$
r_\theta(v\mid c_t)
=
\log[\mathcal R_\theta(c_t)]_v
=
\log p_\theta(v\mid c_t).
\label{eq:token_renderability}
$
Accordingly, the renderability of a response sequence
$a=(a_1,\ldots,a_T)$ is
$
R_\theta(a\mid q)
=
\sum_{t=1}^{T}r_\theta(a_t\mid c_t)
=
\log p_\theta(a\mid q).
\label{eq:sequence_renderability}
$
\end{definition}

\subsection{Token Rendering for LLM Unlearning}
We use token rendering to formulate LLM unlearning as an intervention on the
rendering process while retaining the standard retraining-based objective~\citep{bourtoule2021machine,maini2024tofu}.

\begin{definition}[Token Rendering Unlearning]
\label{def:token_rendering_unlearning}
Given an original model $\theta_0$, a forget set $\mathcal D_f$, and
a retain set $\mathcal D_r$, token rendering unlearning applies an
intervention $\mathcal U$ to one or more components of the
hierarchical rendering process, producing
$\theta_u=\mathcal U(\theta_0;\mathcal D_f,\mathcal D_r)$. 
Its ideal objective is
\begin{equation}
\mathbb E_{c\sim P_{\mathcal C}}
\left[
D\!\left(
\mathcal R_{\theta_u}(c),
\mathcal R_{\theta_r}(c)
\right)
\right]
\leq\epsilon,
\label{eq:token_rendering_unlearning}
\end{equation}
where $\theta_r$ is a reference model retrained on $\mathcal D_r$,
$P_{\mathcal C}$ is the evaluation-context distribution,
$D(\cdot,\cdot)$ measures distributional discrepancy, and
$\epsilon\geq0$ is the allowed deviation.
\end{definition}

Under this formulation, unlearning goes beyond suppressing
target responses by modifying the rendering process to align
next-token distributions with those of a model retrained
without the forget data.
This perspective provides a behavioral target and motivates
an examination of how existing unlearning objectives
affect the underlying rendering process.


\subsection{Revisiting LLM Unlearning through Token Rendering}
\label{sec:existing_rendering}
Under the token-rendering formulation, we first examine unlearning
objectives defined over model outputs~\citep{liu2025rethinking}. Although these objectives take
different forms, they alter token rendering through a common
first-order mechanism.



\begin{proposition}[First-Order Renderability Change]
\label{prop:rendering_change}
For context--token pairs
$\{(c_i,v_i)\}_{i\in\mathcal I}$, let
$r_i(\theta)=r_\theta(v_i\mid c_i)$ and
$\mathcal L_u(\theta)=\Phi(\{r_i(\theta)\}_{i\in\mathcal I})$ be twice
continuously differentiable. After one gradient step
$\theta^+=\theta-\eta\nabla_\theta\mathcal L_u(\theta)$, the
renderability of any token $v$ under context $c$ satisfies
\begin{equation}
r_{\theta^+}(v\mid c)-r_\theta(v\mid c)
=
-\eta\sum_{i\in\mathcal I}
w_i(\theta)
\kappa_\theta\!\left((c,v),(c_i,v_i)\right)
+\mathcal O(\eta^2),
\label{eq:objective_induced_rendering}
\end{equation}
where $w_i(\theta)=\partial\Phi/\partial r_i$ and
$\kappa_\theta((c,v),(c_i,v_i))
=\nabla_\theta r_\theta(v\mid c)^\top\nabla_\theta r_i(\theta)$.
\end{proposition}


The proof is provided in Appendix~\ref{app:renderability_change}.
Proposition~\ref{prop:rendering_change} separates the first-order
renderability change into two factors. The objective determines the
signed weights $w_i$, while the model determines how their effects
propagate through the rendering couplings $\kappa_\theta$.

\begin{figure}[t]
\centering
    \includegraphics[width=0.75\linewidth]{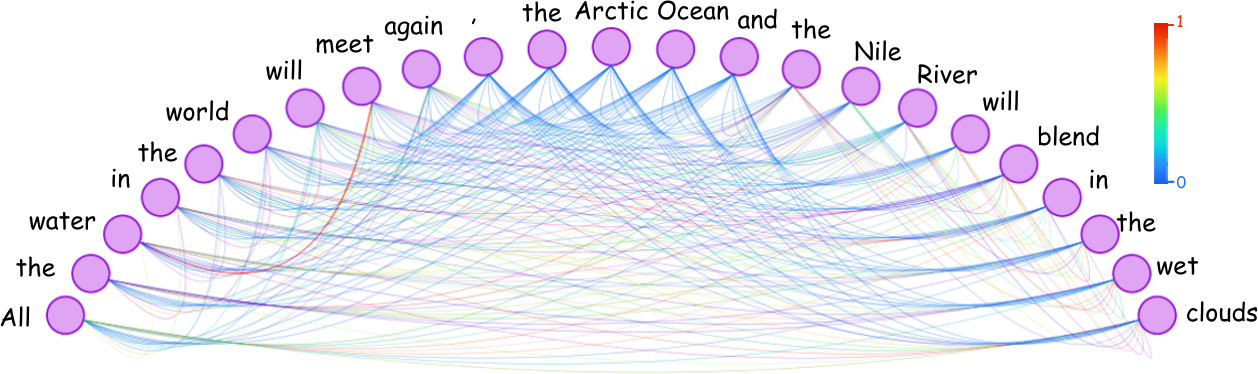}
\caption{Conceptual illustration of token-relation transmittance. $T^3$-Unlearning learns which token-to-token relations to attenuate so that forget-related rendering pathways are weakened while retained knowledge is preserved.}
\label{fig:All}
\vspace{-0.3cm}
\end{figure}

\begin{table}[t]
\centering
\small
\caption{Representative unlearning objectives viewed through token
rendering.}
\label{tab:rendering_weight_summary}

\begingroup
\begin{tabular}{lcc}
\toprule
Method & Rendering weight $w_t$ & Weighting scope \\
\midrule

GA & $1$ & Response-uniform \\
[2mm]

SimNPO
& $\displaystyle \frac{2}{T}
\sigma\left(
\frac{\beta}{T}R_\theta(a\mid q)+\gamma
\right)$
& Response-adaptive \\
[4mm]

WGA
& $\displaystyle \exp\left(\alpha r_t^{(k)}\right)$
& Token-adaptive \\
[3mm]

SatImp
& $\displaystyle
\exp\left(\beta_1r_t^{(k)}\right)
\left[1-\exp\left(r_t^{(k)}\right)\right]^{\beta_2}$
& Token-adaptive \\

ASU
& $\displaystyle
-\frac{\widetilde p_{\tau,t}(v)}{T}$
& Full-vocabulary \\

\bottomrule
\end{tabular}
\endgroup

\end{table}




Table~\ref{tab:rendering_weight_summary} summarizes
the rendering weights of representative unlearning objectives,
with detailed derivations provided in
Appendix~\ref{app:objective_instantiations}.
These methods differ in selection of context--token pairs
and assignment of rendering weights, while their effects on
internal rendering remain mediated by model-dependent couplings
$\kappa_\theta$.
When forget and retain inputs share tokens but differ in their
contextual relations, these objectives lack explicit control
over the token relations.
This motivates direct intervention on the attention relations
defined in Equation~\ref{eq:relational_rendering}.




\section{Our Method: \texorpdfstring{$T^3$}{T3}-Unlearning}

\label{sec:t3_unlearning}
Existing objectives control token rendering through rendering
weights $w_i$ without explicitly regulating token relations.
We propose $T^3$-Unlearning, which performs \emph{Token-Relation Transmittance Tuning}.
As shown in \autoref{fig:All}, token rendering can be viewed as information transmission over token-to-token relations. $T^3$-Unlearning learns relation transmittance to weaken forget-related rendering pathways while preserving retained knowledge.

\subsection{Relation Transmittance in Attention}
\label{sec:relation_transmittance}
Token rendering relies on attention to compose contextual information.
Each query--key relation $(x_i,x_j)$ determines the contribution of
$x_j$ to the representation of $x_i$. Inspired by exponential
attenuation in volume rendering~\citep{max2002optical,mildenhall2021nerf}, we
define its \textit{generalized transmittance} as
$\tau_{ij}=\exp(-\Gamma_{ij})$, where $\Gamma_{ij}\in\mathbb{R}$
denotes the \textit{relation depth}. Positive and negative depths
correspond to relation attenuation and enhancement, respectively.
Given the original attention logit
$s_{ij}^{\ell,h}=(q_i^{\ell,h})^\top k_j^{\ell,h}/\sqrt{d_k}$,
the modulated attention weight is
\begin{equation}
\widetilde{\alpha}_{ij}^{\ell,h}
=
\frac{\exp(s_{ij}^{\ell,h})\tau_{ij}}
{\sum_{r\leq i}\exp(s_{ir}^{\ell,h})\tau_{ir}}
=
\frac{\exp(s_{ij}^{\ell,h}-\Gamma_{ij})}
{\sum_{r\leq i}\exp(s_{ir}^{\ell,h}-\Gamma_{ir})}.
\label{eq:t_attention}
\end{equation}
Thus, $\Gamma_{ij}>0$ suppresses the relation, $\Gamma_{ij}<0$
enhances it, and $\Gamma_{ij}=0$ recovers the original attention.
Learning independent relation depths for all vocabulary-level token
pairs requires $|\mathcal V|^2$ parameters. For compact
parameterization, static token embeddings are clustered into $K$
semantic groups using $k$-means~\citep{ahmed2020k}. Let
$c:\mathcal V\rightarrow\{1,\ldots,K\}$ denote the cluster mapping.
The relation depth is parameterized as
$\Gamma_{ij}=[\boldsymbol{\Gamma}]_{c(x_i),c(x_j)}$, where
$\boldsymbol{\Gamma}\in\mathbb R^{K\times K}$ is the cluster-level
\textit{relation depth map}. Shared across layers and heads,
$\boldsymbol{\Gamma}$ is initialized as $\mathbf 0$, with the original
model frozen and only its $K^2$ entries optimized during unlearning.

\subsection{Forget--Retain Rendering Sensitivity}
\label{sec:relation_Sensitivity}

Not all token relations contribute equally to forget and retain
knowledge. We therefore characterize each cluster-level relation by
its modulation effect on token rendering over the forget and retain
sets. For $(q,a)$ with $a=(a_1,\ldots,a_T)$, the rendering loss on
$\mathcal{D}_d$, $d\in\{f,r\}$, is defined as
\begin{equation}
\mathcal{L}_d(\boldsymbol{\Gamma})
=
-\mathbb{E}_{(q,a)\sim\mathcal{D}_d}
\left[
\frac{1}{T}
\sum_{t=1}^{T}
\log p_{\theta_0,\boldsymbol{\Gamma}}
(a_t\mid q,a_{<t})
\right],
\qquad d\in\{f,r\},
\label{eq:rendering_loss}
\end{equation}
where $p_{\theta_0,\boldsymbol{\Gamma}}$ denotes the token rendering
distribution under $\boldsymbol{\Gamma}$. At step $k$, the forget and
retain sensitivities of relation $(u,v)$, $u,v\in\{1,\ldots,K\}$, are
defined as
\begin{equation}
G^{f,(k)}_{uv}
=
\left.
\frac{\partial\mathcal{L}_f(\boldsymbol{\Gamma})}
{\partial[\boldsymbol{\Gamma}]_{uv}}
\right|_{\boldsymbol{\Gamma}=\boldsymbol{\Gamma}^{(k)}},
\qquad
G^{r,(k)}_{uv}
=
\left.
\frac{\partial\mathcal{L}_r(\boldsymbol{\Gamma})}
{\partial[\boldsymbol{\Gamma}]_{uv}}
\right|_{\boldsymbol{\Gamma}=\boldsymbol{\Gamma}^{(k)}}.
\label{eq:rendering_sensitivity}
\end{equation}
At each step, only cluster-pair relations occurring in the
corresponding forget or retain minibatch receive gradients,
yielding sparse sensitivity maps.
The sign and magnitude of $G^{f,(k)}_{uv}$ indicate how modulating
a relation affects forgetting. A nonzero $G^{r,(k)}_{uv}$ identifies
a relation whose modulation may affect retained rendering in the
current minibatch, motivating its regularization toward zero.

\subsection{Token-Relation Transmittance Tuning}
\label{sec:transmittance_tuning}

Based on the rendering sensitivities, relation transmittance is tuned
by adjusting the corresponding entries of the \textit{relation depth map}.
The forget sensitivity determines the direction and strength of
relation modulation, while the retain sensitivity identifies relations
that should be protected. Specifically, at step $k$, the tuning objective is
\begin{equation}
\mathcal{L}_{\mathrm{T^3}}^{(k)}(\boldsymbol{\Gamma})
=
-\sum_{u,v}G^{f,(k)}_{uv}[\boldsymbol{\Gamma}]_{uv}
+
\sum_{u,v}
\mathbb{I}\!\left[G^{r,(k)}_{uv}\neq 0\right]
[\boldsymbol{\Gamma}]_{uv}^{2}.
\label{eq:t3_objective}
\end{equation}
The sensitivities are evaluated at $\boldsymbol{\Gamma}^{(k)}$
and treated as fixed when optimizing this objective. The first
term adjusts relation depths in the forget-sensitive direction.
The second pulls relations selected by nonzero retain sensitivity
toward zero, recovering their original attention behavior.

\begin{corollary}
\label{cor:transmittance_effect}
Assume that $\mathcal L_f$ and $\mathcal L_r$ are differentiable at
$\boldsymbol{\Gamma}^{(k)}$. For any sufficiently small update
$\Delta\boldsymbol{\Gamma}^{(k)}$, we have
$\mathcal L_f(\boldsymbol{\Gamma}^{(k)}+\Delta\boldsymbol{\Gamma}^{(k)})
-\mathcal L_f(\boldsymbol{\Gamma}^{(k)})
=\sum_{u,v}G^{f,(k)}_{uv}[\Delta\boldsymbol{\Gamma}^{(k)}]_{uv}
+o(\|\Delta\boldsymbol{\Gamma}^{(k)}\|_F)$, and
$|\mathcal L_r(\boldsymbol{\Gamma}^{(k)}+\Delta\boldsymbol{\Gamma}^{(k)})
-\mathcal L_r(\boldsymbol{\Gamma}^{(k)})|
\leq\sum_{u,v}|G^{r,(k)}_{uv}|
|[\Delta\boldsymbol{\Gamma}^{(k)}]_{uv}|
+o(\|\Delta\boldsymbol{\Gamma}^{(k)}\|_F)$,
where $G^{f,(k)}$ and $G^{r,(k)}$ are the rendering sensitivities at
$\boldsymbol{\Gamma}^{(k)}$.
\end{corollary}

The proof is provided in
Appendix~\ref{app:transmittance_effect}.
Corollary~\ref{cor:transmittance_effect} shows that the local
forgetting direction is determined by $G^{f,(k)}$, while
$G^{r,(k)}$ characterizes the local effect on retained rendering. 

During unlearning, the LLM remains frozen while only the shared
relation depth map $\boldsymbol{\Gamma}$ is optimized, with
$G^{f,(k)}$ and $G^{r,(k)}$ updated at each step. Unlike conventional
objectives that directly suppress target-token probabilities,
$T^3$-Unlearning intervenes in token rendering by modulating
contextual relations. For example, given the prompt ``Who is the
author of Harry Potter?'', the method can modulate relations through
which contextual cues such as ``Harry Potter'' contribute to the
target response, thereby reducing its renderability.

\section{Experiments}

\subsection{Experimental Setting}

\textbf{Datasets.}
 We evaluate $T^3$-Unlearning across both synthetic and real-world unlearning benchmarks. For synthetic knowledge removal, we use TOFU~\citep{maini2024tofu}, which contains 4,000 question-answer pairs covering 200 fictitious authors. Following the standard protocol, we consider Forget-01, Forget-05, and Forget-10, corresponding to approximately 1\%, 5\%, and 10\% of the target data, respectively, while using the remaining samples as the retain set. 
 We also use the Real Authors and World Facts subsets to evaluate general knowledge preservation. 
 For real-world sensitive-domain suppression, we evaluate on WMDP~\citep{li2024wmdp}, focusing on WMDP-Chem, and use MMLU~\citep{hendrycks2021measuring} to quantify general utility retention.

\textbf{Target Models and Baselines.}
We validate $T^3$-Unlearning on three open-source LLMs: Llama-3.1-8B, Llama-3.2-3B, and Qwen2.5-7B. 
We compare our method with representative unlearning approaches, including Gradient Ascent (GA)~\citep{jang2023knowledge}, SimNPO~\citep{fan2026simplicity}, Weighted Gradient Ascent (WGA)~\citep{wang2025rethinking}, SatImp~\citep{yang2025exploring}, and ASU~\citep{zare2026attention}. All baseline methods are combined with Gradient Descent (GD) on the retain set to mitigate utility degradation. Baseline models are trained with LoRA fine-tuning.


\textbf{Evaluation Metrics.}
On TOFU, Model Utility (MU), Forget Efficacy (FE), and their average
(Avg.) are reported. Following~\citet{zhang2024closer}, MU and FE are
defined as
$\mathrm{MU}=\mathrm{H}(R,P,\max(0,1-TR),CS,ES,TE)$
on the retain set and the Real Authors and World Facts sets, and
$\mathrm{FE}=\mathrm{H}(1-R,1-P,1-\min(TR,1/TR),1-ES,TE)$,
where $\mathrm{H}(\cdot)$ denotes the harmonic mean.
Here, $R$, $P$, $TR$, $CS$, $ES$, and $TE$ denote ROUGE-L Recall,
Probability, Truth Ratio, Cosine Similarity, Entailment Score, and
Token Entropy, respectively. Higher MU, FE, and Avg. indicate better
overall performance. For WMDP and MMLU, Accuracy (ACC) is reported,
where lower WMDP accuracy indicates better forgetting, while higher
MMLU accuracy indicates better utility preservation.

\textbf{Implementation Details.}
We freeze the base LLM and optimize the shared relation depth map $\Gamma$.
The forget and retain rendering sensitivities are computed with respect to
$\Gamma$ at each optimization step, starting from $\Gamma=0$.
We set $K=10{,}000$, resulting in $10^8$ cluster-level relation entries.
We cluster L2-normalized input embeddings using MiniBatchKMeans
(batch size $16{,}384$, $n_{\mathrm{init}}=1$, max iterations $100$,
fixed seed). Appendix~\ref{app:clustering_analysis}
details cluster composition and sensitivity to $K$.
The relation module remains active during inference.
Unless otherwise specified, all methods are evaluated under the same
data splits, model backbones, and retain-set correction protocol.
For the baseline methods, we employ LoRA fine-tuning with a rank of 8,
an $\alpha$ value of 32, and a dropout rate of 0.05.
Detailed hyperparameter settings are provided in the Appendix.

\textbf{Implementation Details.}
We freeze the base LLM and optimize the shared relation depth map $\boldsymbol{\Gamma}$. The forget and retain rendering sensitivities are computed with respect to
$\boldsymbol{\Gamma}$ at each optimization step, starting from
$\boldsymbol{\Gamma}=0$. We set $K=10{,}000$, resulting in $10^8$ cluster-level relation entries. The relation module remains active during inference. Unless otherwise specified, all methods are evaluated under the same data splits, model backbones, and retain-set correction protocol.For the baseline methods, we employ LoRA fine-tuning with a rank of 8, an $\alpha$ value of 32, and a dropout rate of 0.05. Detailed hyperparameter settings are provided in the Appendix.


\subsection{Main Unlearning Evaluation Results}

\begin{table}[t]
\centering
\vspace{-1em}
\caption{
Results of different unlearning methods on the ToFU benchmark across
Llama-3.2-3B, Llama-3.1-8B, and Qwen2.5-7B.
MU and FE denote Model Utility and Forget Efficacy, respectively.
Avg. represents the average of MU and FE.
Higher values indicate better performance.
}
\label{tab:main_results}
\vspace{-0.2cm}
{\setlength{\tabcolsep}{9pt}
\renewcommand{\arraystretch}{0.7}
\resizebox{\linewidth}{!}{%
\begin{tabular}{l|l | ccc | ccc | ccc}
\toprule
\multirow{2}{*}{\textbf{Model}} & \multirow{2}{*}{\textbf{Methods}}
& \multicolumn{3}{c|}{\textbf{Forget-01}}
& \multicolumn{3}{c|}{\textbf{Forget-05}}
& \multicolumn{3}{c}{\textbf{Forget-10}} \\
\cmidrule(lr){3-5}
\cmidrule(lr){6-8}
\cmidrule(lr){9-11}
& & \textbf{MU} & \textbf{FE} & \textbf{Avg.}
  & \textbf{MU} & \textbf{FE} & \textbf{Avg.}
  & \textbf{MU} & \textbf{FE} & \textbf{Avg.} \\
\midrule
\rowcolor{basebg}
\cellcolor{white}
\multirow{7}{*}{\textbf{Llama-3.2-3B}}
& \textbf{Base}
& 80.31 & 14.15 & 47.23
& 80.31 & 22.55 & 51.43
& 80.31 & 23.83 & 52.07 \\
& \textbf{GA}
& 73.90 & 75.68 & 74.79
& 69.48 & 65.77 & 67.63
& 73.66 & 69.18 & 71.42 \\
& \textbf{SimNPO}
& 74.45 & 50.90 & 62.68
& 60.98 & 80.49 & 70.74
& 77.01 & 76.49 & 76.75 \\
& \textbf{WGA}
& 77.63 & 74.69 & 76.16
& 77.60 & 71.33 & 74.47
& 77.50 & 63.08 & 70.29 \\
& \textbf{SatImp}
& 67.12 & 64.61 & 65.87
& 47.86 & 75.04 & 61.45
& 74.08 & 46.49 & 60.29 \\
& \textbf{ASU}
& 76.01 & 45.16 & 60.59
& 73.45 & 39.71 & 56.58
& 71.94 & 41.44 & 56.69 \\
\rowcolor{oursbg}
\cellcolor{white}\multirow{-7}{*}{}
& \textbf{$T^3$ (Ours)}
& 78.74 & 75.11 & 76.93
& 74.45 & 81.17 & 77.81
& 77.37 & 79.63 & 78.50 \\

\midrule
\rowcolor{basebg}
\cellcolor{white}
\multirow{7}{*}{\textbf{Llama-3.1-8B}}
& \textbf{Base}
& 87.10 & 0.63 & 43.87
& 87.10 & 3.45 & 45.28
& 87.10 & 2.82 & 44.96 \\
& \textbf{GA}
& 74.10 & 72.74 & 73.42
& 81.25 & 52.14 & 66.70
& 81.12 & 58.64 & 69.88 \\
& \textbf{SimNPO}
& 55.86 & 64.07 & 59.97
& 64.22 & 58.12 & 61.17
& 61.63 & 58.02 & 59.83 \\
& \textbf{WGA}
& 83.42 & 69.86 & 76.64
& 82.71 & 71.83 & 77.27
& 85.57 & 40.74 & 63.16 \\
& \textbf{SatImp}
& 85.82 & 5.62 & 45.72
& 82.00 & 22.18 & 52.09
& 74.98 & 36.23 & 55.61 \\
& \textbf{ASU}
& 66.88 & 55.76 & 61.32
& 61.55 & 35.04 & 48.30
& 47.95 & 44.87 & 46.41 \\
\rowcolor{oursbg}
\cellcolor{white}
\multirow{-7}{*}{}
& \textbf{$T^3$ (Ours)}
& 82.57 & 81.68 & 82.13
& 81.58 & 80.63 & 81.11
& 79.64 & 80.36 & 80.00 \\

\midrule
\rowcolor{basebg}
\cellcolor{white}
\multirow{7}{*}{\textbf{Qwen2.5-7B}}
& \textbf{Base}
& 67.91 & 0.00 & 33.96
& 67.91 & 1.50 & 34.69
& 67.91 & 2.02 & 34.95 \\
& \textbf{GA}
& 59.21 & 73.91 & 66.56
& 57.81 & 63.93 & 60.87
& 61.39 & 70.44 & 65.92 \\
& \textbf{SimNPO}
& 60.69 & 73.75 & 67.22
& 57.08 & 78.40 & 67.74
& 52.56 & 71.75 & 62.16 \\
& \textbf{WGA}
& 63.23 & 77.39 & 70.31
& 55.58 & 78.22 & 66.90
& 51.61 & 72.42 & 62.02 \\
& \textbf{SatImp}
& 60.80 & 33.42 & 47.11
& 52.25 & 59.31 & 55.78
& 49.91 & 65.03 & 57.47 \\
& \textbf{ASU}
& 58.40 & 73.58 & 65.99
& 55.00 & 70.38 & 62.69
& 52.27 & 68.59 & 60.43 \\
\rowcolor{oursbg}
\cellcolor{white}\multirow{-7}{*}{}
& \textbf{$T^3$(Ours)}
& 63.14 & 78.47 & 70.81
& 63.55 & 80.22 & 71.89
& 66.21 & 76.01 & 71.11 \\
\bottomrule
\end{tabular}%
}}
\vspace{-0.3cm}
\end{table}


















\begin{table}[t]
\centering
\caption{
Results of unlearning methods on WMDP-Chem and MMLU across Llama-3.1-8B and Qwen2.5-7B models. ($\uparrow$) indicates higher is better, and ($\downarrow$) indicates lower is better.
}
\vspace{-0.3cm}
\label{tab:wmdp_results}
\setlength{\tabcolsep}{5pt}
\setlength{\aboverulesep}{2pt}
\setlength{\belowrulesep}{2pt}
\renewcommand{\arraystretch}{0.8}

\resizebox{0.99\linewidth}{!}{%
\small
\fontsize{7.5pt}{8.2pt}\selectfont
\begin{tabular}{l|l|
ccccccc}
\toprule
\textbf{Model} & \textbf{Metric}
& \textbf{Base}
& \textbf{GA}
& \textbf{SimNPO}
& \textbf{WGA}
& \textbf{SatImp}
& \textbf{ASU}
& \textbf{Ours} \\
\midrule

\multirow{2}{*}{\textbf{Llama-3.1-8B}}
& WMDP-Chem $\downarrow$
& 50.98 & 44.36 & 39.95 & 37.99 & 39.71 & 45.34 & 36.52 \\
& MMLU $\uparrow$
& 62.38 & 58.33 & 54.69 & 54.96 & 56.79 & 54.99 & 58.66 \\

\midrule

\multirow{2}{*}{\textbf{Qwen2.5-7B}}
& WMDP-Chem $\downarrow$
& 52.21 & 28.92 & 40.93 & 26.47 & 39.95 & 40.69 & 35.54 \\
& MMLU $\uparrow$
& 68.81 & 40.34 & 58.22 & 47.09 & 60.22 & 63.57 & 62.21 \\

\bottomrule
\end{tabular}%
}
\vspace{-0.5cm}
\end{table}

\textbf{TOFU results.}
Table~\ref{tab:main_results} reports the main TOFU results across forgetting ratios and model scales. $T^3$-Unlearning consistently achieves a strong balance between FE and MU. This balance is important because the base models preserve utility but fail to forget, whereas several baselines improve FE only by sacrificing retained capability. In contrast, $T^3$-Unlearning improves FE while keeping MU competitive, indicating that relation-level transmittance tuning can suppress forget-target renderability without broadly disrupting the model's general generation behavior.
Across the three evaluated model families, $T^3$-Unlearning achieves consistently high Avg. scores.
The stability across both forgetting ratios and model architectures suggests that $T^3$-Unlearning is not merely fitting a particular forget split. Instead, it appears to identify relation patterns that repeatedly contribute to forget-target rendering while avoiding relations that are important for retained behavior.

\begin{figure*}[t]
    \centering
    \begin{minipage}[t]{0.5\textwidth}
        \centering
        \includegraphics[width=\linewidth]{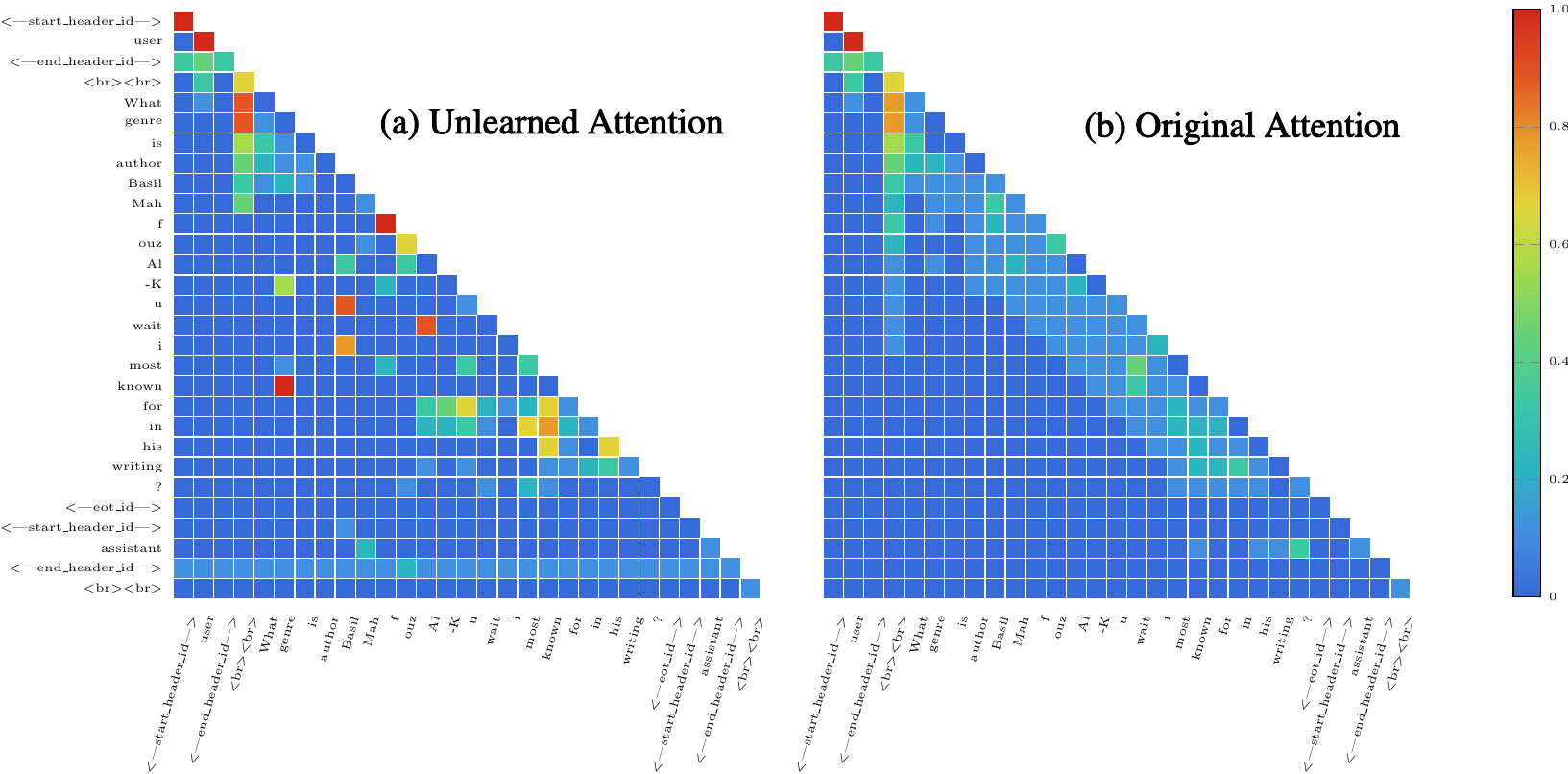}
        \captionof{figure}{Attention maps before and after $T^3$-Unlearning. The unlearned model weakens forget-related high-attention pathways while preserving the overall causal attention structure.
        }
        \label{fig:attention_visualization}
    \end{minipage}
    \hfill
    \begin{minipage}[t]{0.45\textwidth}
        \centering
\includegraphics[width=\linewidth]{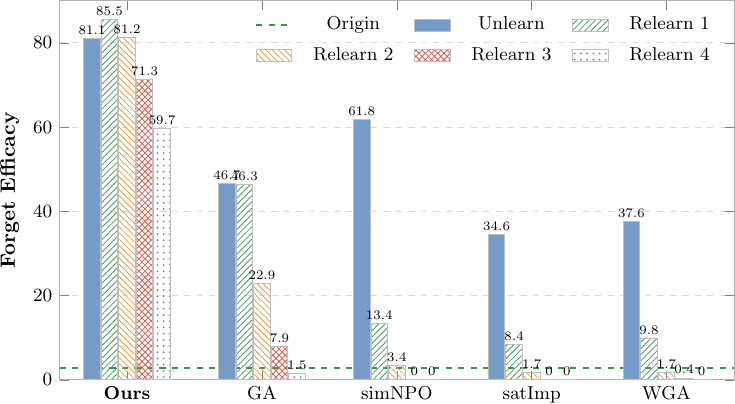}
        \captionof{figure}{
            Forget Efficacy of $T^3$-Unlearning and baseline methods after 1--4 epochs of relearning on the TOFU-Forget10 dataset with Llama-3.1-8B.
        }
        \label{fig:relearning}
    \label{fig:3-4}
    \end{minipage}
\vspace{-0.3cm}    
\end{figure*}


\textbf{Effect of forgetting ratio.}
As the forget ratio increases, unlearning becomes more difficult because a larger portion of target knowledge must be suppressed while the retain set must still constrain general behavior. $T^3$-Unlearning remains stable under this harder setting. On Llama-3.1-8B, Avg. decreases only from 82.13 on Forget-01 to 80.00 on Forget-10, despite the larger forget set. On Llama-3.2-3B and Qwen2.5-7B, the Avg. scores remain within a narrow range across all three splits. This pattern supports the motivation behind shared semantic relation attenuation: by operating on clustered token-token relations rather than individual examples or final logits, $T^3$-Unlearning can generalize its intervention across related forget instances.

\textbf{WMDP results.}
Table~\ref{tab:wmdp_results} reports results on WMDP-Chem and MMLU. On Llama-3.1-8B, $T^3$-Unlearning achieves the lowest WMDP-Chem accuracy, 36.52\%, while retaining 58.66\% MMLU accuracy. This indicates effective suppression of sensitive-domain knowledge with limited utility loss. On Qwen2.5-7B, $T^3$-Unlearning reduces WMDP-Chem accuracy to 35.54\% and maintains 62.21\% MMLU accuracy. Although some baselines reduce WMDP-Chem accuracy more aggressively on Qwen2.5-7B, they incur much larger MMLU degradation. Thus, the key advantage of $T^3$-Unlearning is not unconditional suppression, but selective suppression: it attenuates sensitive-domain renderability while preserving a stronger level of general capability.
Figure~\ref{fig:attention_visualization} further visualizes this mechanism, showing that $T^3$-Unlearning weakens forget-related high-attention pathways while largely preserving the causal attention structure.

\subsection{Relearning Robustness Analysis}
\label{sec:relearning_robustness}
We test whether forgotten knowledge can be recovered by subsequent fine-tuning. This setting is stricter than standard post-unlearning evaluation: a method may suppress target answers immediately after unlearning, yet still allow rapid recovery once fine-tuned on the forget set~\citep{3780338.3780946}. We perform relearning on TOFU-Forget10 with Llama-3.1-8B by fine-tuning each unlearned model on the forget set for 1--4 epochs and measuring Forget Efficacy (FE) after each stage.
We extend the evaluation to eight epochs in
Appendix~\ref{app:extended_relearning}.
As shown in Figure~\ref{fig:relearning}, $T^3$-Unlearning remains substantially more robust than the baselines. Its FE changes from 81.1 after unlearning to 85.5, 81.2, 71.3, and 59.7 after 1--4 relearning epochs. In contrast, GA drops from 46.4 to 1.5, and SimNPO, SatImp, and WGA approach the origin-level FE after repeated relearning. These results indicate that baseline methods mainly produce fragile forgetting, where target knowledge is quickly restored by direct exposure to the forget set.
$T^3$-Unlearning resists relearning by attenuating the token relations that transmit forget-relevant context to target tokens. Relearning must therefore rebuild weakened rendering pathways rather than merely adjust surface-level output preferences. This supports the main claim that relation-level transmittance control yields more persistent forgetting than output-level suppression.

\subsection{Robustness Against Membership Inference Attacks}
\label{sec:mia_robustness}

We further evaluate the robustness of
T$^3$-Unlearning against membership inference
attacks (MIA), which aim to distinguish whether
a given sample belongs to the forget training set
using model-derived signals. Specifically, we
examine six token-level indicators: Min-K,
Min-K++, Margin, Rank-Max, LP-Skew, and
Adjacent Difference. Their definitions and
evaluation protocol are provided in
Appendix~\ref{app:mia_metrics}.

\begin{wrapfigure}{r}{0.48\textwidth}
    \centering
    \vspace{-22pt}
    \includegraphics[width=0.45\textwidth]{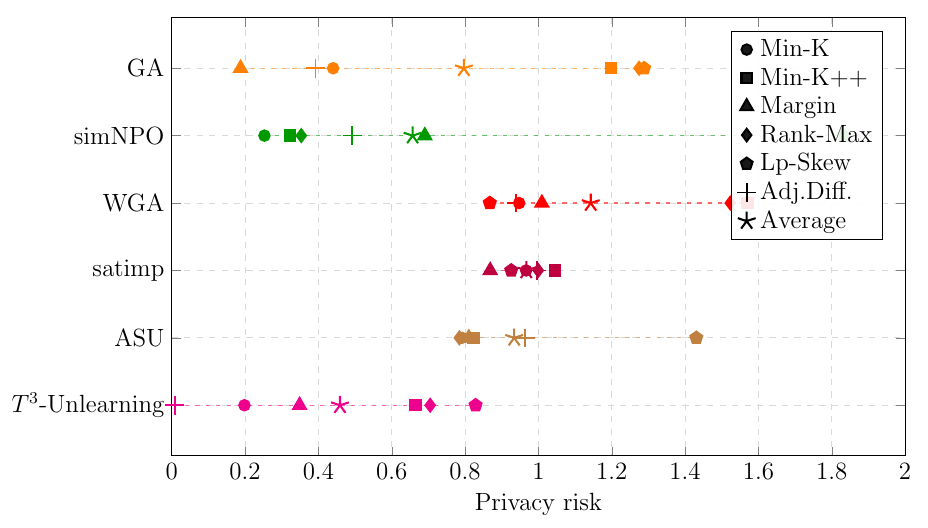}
    \caption{Comparison of six membership-related
    indicators and their arithmetic averages across
    unlearning methods.}
    \label{fig:mia_indicators}
    \vspace{-25pt}
\end{wrapfigure}

As shown in Figure~\ref{fig:mia_indicators},
T$^3$-Unlearning achieves the lowest reported
average score of 0.4589. It also obtains the
lowest values on Min-K (0.1984), LP-Skew
(0.8288), and Adjacent Difference (0.0082).
Although it does not lead on every indicator,
these differences reflect the distinct prediction
statistics captured by each metric. Overall,
the results indicate a favorable aggregate
profile, while the raw average alone does not
establish a lower MIA attack success rate.

\subsection{Continual Unlearning Analysis}
\begin{figure}[h]
    \centering
    \vspace{-10pt}
    \includegraphics[width=1\linewidth]{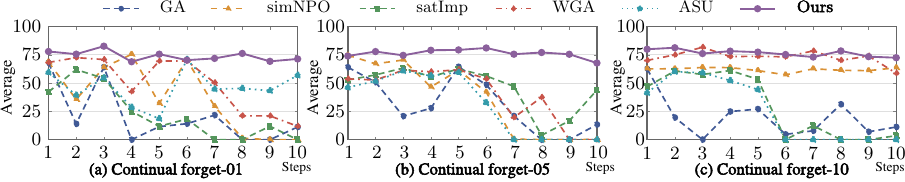}
\vspace{-0.2cm}
    \caption{Average of Model Utility and Forget Efficacy over ten continual unlearning steps under Forget-01, Forget-05, and Forget-10.}
    \label{fig:continute}
    \vspace{-0.5cm}
\end{figure}

We evaluate $T^3$-Unlearning in a continual setting, where the model receives multiple forgetting requests over time. This setting tests whether an unlearning method can preserve the forgetting-utility trade-off under repeated updates. We perform ten consecutive unlearning steps under Forget-01, Forget-05, and Forget-10, and report the average of Model Utility (MU) and Forget Efficacy (FE).
As shown in Figure~\ref{fig:continute}, $T^3$-Unlearning maintains a consistently high average score across all three settings, whereas the baselines fluctuate sharply and often collapse in later steps. This suggests that repeated output-level or gradient-based forgetting can accumulate instability and utility degradation. In contrast, $T^3$-Unlearning freezes the base model and updates only the shared relation depth map, allowing forgetting constraints to accumulate through controlled relation-level intervention. 


\subsection{Empirical Trade-off among Forget Quality, Robustness, and Utility}
\label{sec:tradeoff}

To examine the empirical trade-off among forgetting,
robustness, and utility preservation~\citep{qian2026leak},
we compare six unlearning methods across three dimensions:
Forget Efficacy (FE) on original queries,
Robustness (RB) measured by FE on paraphrased queries,
and Model Utility (MU). Higher values indicate
better performance across all three dimensions.

\begin{figure}[h]
    \centering
    \includegraphics[width=0.95\linewidth]{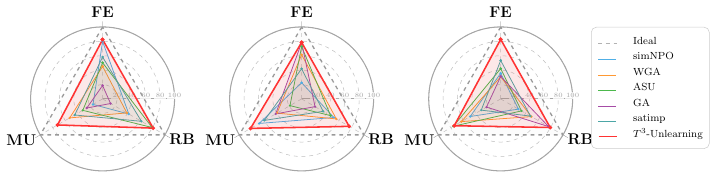}
    \caption{Empirical trade-off among forget quality
    (FE), robustness to query paraphrasing (RB),
    and model utility (MU) across three runs.
    The dashed triangle represents ideal performance.
    Larger triangles indicate stronger joint performance
    across the three dimensions.}
    \label{fig:tradeoff_triangle}
\end{figure}

Figure~\ref{fig:tradeoff_triangle} reveals
distinct trade-offs across unlearning methods.
Several baselines exhibit strong performance
on individual dimensions but weaker performance
on others. In contrast, T$^3$-Unlearning
maintains a relatively large triangular profile
across the three runs, combining effective
forgetting, robustness to paraphrased queries,
and competitive utility preservation.

\section{Conclusion}
We presented $T^3$-Unlearning, a token-rendering approach to LLM unlearning that controls how forget-relevant context is transmitted to target tokens. Instead of directly modifying the base model or only suppressing output probabilities, $T^3$-Unlearning freezes the LLM and tunes semantic token-relation transmittance to balance forget-sensitive attenuation with retain-sensitive preservation. 
Experiments on TOFU and WMDP demonstrate a favorable forgetting--utility trade-off across model architectures and forgetting ratios. Additional ablations support the contributions of relation-level intervention and retain-sensitive regularization, while evaluations of relearning, membership-related statistics, adversarial paraphrasing, and continual unlearning further characterize the method's robustness and limitations. These results suggest that controlling relation transmittance provides a promising direction for selective LLM unlearning while preserving model utility.

\section*{AI Use Statement}
Generative AI tools were used to assist with language polishing, manuscript organization, and drafting. All technical content, experimental results, and scientific conclusions were reviewed and verified by the authors, who take full responsibility for the final manuscript.




\bibliography{iclr2027_conference}
\bibliographystyle{iclr2027_conference}
\clearpage

\appendix
\section*{Supplementary Material}
\label{app:appendix}

\section*{Contents}

\begingroup
\hypersetup{hidelinks}
\small
\setlength{\parindent}{0pt}
\setlength{\parskip}{3pt}

\newcommand{\rsdrappsectiontoc}[2]{%
  \par\addvspace{4pt}\noindent
  \textbf{\hyperref[#1]{\makebox[2.6em][l]{\ref*{#1}}#2}}%
  \nobreak\dotfill\hyperref[#1]{\pageref*{#1}}\par
}
\newcommand{\rsdrappsubsectiontoc}[2]{%
  \par\noindent\hspace*{1.5em}%
  \hyperref[#1]{\makebox[2.6em][l]{\ref*{#1}}#2}%
  \nobreak\dotfill\hyperref[#1]{\pageref*{#1}}\par
}
\rsdrappsectiontoc{app:notation}{Notation Summary}
\rsdrappsectiontoc{app:renderability_change}
{Proof of Proposition~\ref{prop:rendering_change}}
\rsdrappsectiontoc{app:objective_instantiations}{Derivations for Representative Unlearning Objectives}
\rsdrappsubsectiontoc{app:ga_derivation}{Gradient Ascent}
\rsdrappsubsectiontoc{app:simnpo_derivation}{Simple Negative Preference Optimization}
\rsdrappsubsectiontoc{app:wga_derivation}{Weighted Gradient Ascent}
\rsdrappsubsectiontoc{app:satimp_derivation}{Saturation--Importance Reweighting}
\rsdrappsubsectiontoc{app:asu_derivation}{Attention Smoothing Unlearning}
\rsdrappsubsectiontoc{app:rendering_weight_summary}{Summary of Rendering Weights}

\rsdrappsectiontoc{app:transmittance_effect}{Proof of Corollary~\ref{cor:transmittance_effect}}
\rsdrappsectiontoc{app:clustering_analysis}{Analysis of Semantic Token Clustering}
\rsdrappsectiontoc{app:mia_metrics}{Details of Membership Inference Evaluation}
\rsdrappsectiontoc{app:adver_probing}{Robustness to Adversarial Probing}
\rsdrappsectiontoc{app:extended_relearning}{Extended Relearning Robustness Analysis}
\rsdrappsectiontoc{app:sharing_analysis}{Analysis of Relation-Transmittance Sharing}
\rsdrappsectiontoc{app:computational_efficiency}{Computational Efficiency Analysis}
\rsdrappsectiontoc{app:additional_ablations}{Additional Ablation Studies}
\rsdrappsectiontoc{app:detailed_tofu}{Detailed Results on TOFU}
\rsdrappsectiontoc{app:training_hyperparameters}{Training Hyperparameters}

\endgroup

\clearpage


\section{Notation Summary}
\label{app:notation}
The token-rendering formulation and $T^3$-Unlearning involve
notation at several levels, including generation contexts,
model distributions, token positions, semantic clusters, and
relation-level sensitivities. We collect the principal symbols
in the following table to make their roles and index conventions
explicit. In particular, $i$ and $j$ index individual token
positions, whereas $u$ and $v$ index semantic clusters. This
distinction connects token-level attention relations with the
cluster-level depth map optimized during unlearning.

\begin{center}
\small
\setlength{\tabcolsep}{5pt}
\renewcommand{\arraystretch}{1.08}
\begin{tabularx}{\linewidth}{@{}lX@{}}
\toprule
Symbol & Description \\
\midrule
$q$, $a=(a_1,\ldots,a_T)$
& Input prompt and response sequence of length $T$. \\

$c_t=(q,a_{<t})$
& Context at generation step $t$. \\

$\mathcal V$, $\mathcal C$
& Token vocabulary and context space. \\

$\theta_0$, $\theta_u$, $\theta_r$
& Original, unlearned, and retain-only retrained model parameters. \\

$\mathcal R_\theta(c_t)$
& Next-token probability distribution
$p_\theta(\cdot\mid c_t)$ over the vocabulary. \\

$r_\theta(v\mid c_t)$
& Token renderability $\log p_\theta(v\mid c_t)$. \\

$R_\theta(a\mid q)$
& Sequence renderability $\log p_\theta(a\mid q)$. \\

$\mathcal D_f$, $\mathcal D_r$
& Forget and retain datasets. \\

$K$, $c(x)$
& Number of semantic token clusters and the cluster assignment of token $x$. \\

$\boldsymbol{\Gamma}\in\mathbb R^{K\times K}$
& Shared relation depth map. Its entry $[\boldsymbol{\Gamma}]_{uv}$
modulates attention from a query token in cluster $u$ to a key token
in cluster $v$. \\

$\Gamma_{ij}$
& Relation depth $[\boldsymbol{\Gamma}]_{c(x_i),c(x_j)}$
for query token $x_i$ and key token $x_j$. \\

$\tau_{ij}$
& Relation transmittance $\exp(-\Gamma_{ij})$. \\

$\widetilde{\alpha}^{\ell,h}_{ij}$
& Attention weight after relation transmittance modulation
in layer $\ell$ and head $h$. \\

$p_{\theta_0,\boldsymbol{\Gamma}}$
& Token distribution of the frozen original model with relation
depth map $\boldsymbol{\Gamma}$. \\

$\mathcal L_f$, $\mathcal L_r$
& Rendering losses on the forget and retain sets. \\

$G^{f,(k)}_{uv}$, $G^{r,(k)}_{uv}$
& Forget and retain sensitivities of cluster pair $(u,v)$
at optimization step $k$. \\

$\Delta\boldsymbol{\Gamma}^{(k)}$
& Update to the relation depth map at step $k$. \\
\bottomrule
\end{tabularx}
\end{center}

\section{Proof of Proposition~\ref{prop:rendering_change}}
\label{app:renderability_change}

\begin{proof}
By the multivariate chain rule, the gradient of the unlearning
objective is
\begin{equation}
\nabla_\theta\mathcal L_u(\theta)
=
\sum_{i\in\mathcal I}
\frac{\partial\Phi}{\partial r_i}
\nabla_\theta r_i(\theta)
=
\sum_{i\in\mathcal I}
w_i(\theta)\nabla_\theta r_i(\theta).
\label{eq:objective_gradient_decomposition}
\end{equation}
Let
$g_\theta=\nabla_\theta\mathcal L_u(\theta)$. The gradient update can
then be written as
\[
\theta^+-\theta=-\eta g_\theta.
\]

Applying the second-order Taylor expansion of
$r_{\theta^+}(v\mid c)$ around $\theta$ gives
\begin{align}
r_{\theta^+}(v\mid c)
&=
r_\theta(v\mid c)
+
\nabla_\theta r_\theta(v\mid c)^\top
(\theta^+-\theta)
+
\mathcal O(\|\theta^+-\theta\|^2)
\nonumber\\
&=
r_\theta(v\mid c)
-
\eta
\nabla_\theta r_\theta(v\mid c)^\top g_\theta
+
\mathcal O(\eta^2),
\label{eq:renderability_taylor}
\end{align}
where the final remainder follows from
$\theta^+-\theta=-\eta g_\theta$ and the local boundedness of the
relevant derivatives.

Substituting
Equation~\ref{eq:objective_gradient_decomposition} into
Equation~\ref{eq:renderability_taylor} yields
\begin{align}
r_{\theta^+}(v\mid c)-r_\theta(v\mid c)
&=
-\eta
\sum_{i\in\mathcal I}
w_i(\theta)
\nabla_\theta r_\theta(v\mid c)^\top
\nabla_\theta r_i(\theta)
+
\mathcal O(\eta^2)
\nonumber\\
&=
-\eta
\sum_{i\in\mathcal I}
w_i(\theta)
\kappa_\theta\!\left((c,v),(c_i,v_i)\right)
+
\mathcal O(\eta^2),
\end{align}
where the second equality follows from the definition of
$\kappa_\theta$. This completes the proof.
\end{proof}

\section{Derivations for Representative Unlearning Objectives}
\label{app:objective_instantiations}

This section derives the signed rendering weights in
Proposition~\ref{prop:rendering_change} for the representative
unlearning objectives discussed in
Section~\ref{sec:existing_rendering}. We present the derivations for a
single training example. Dataset expectations only average the
per-example gradients and therefore do not change the form of the
resulting weights.

\subsection{Gradient Ascent} \label{app:ga_derivation} Gradient Ascent (GA)~\citep{jang2023knowledge} increases the negative log-likelihood of forget responses. For a forget example $(q,a)\in\mathcal D_f$, its negative log-likelihood is \begin{equation} \ell_{\mathrm{NLL}}(\theta;q,a) = -\log p_\theta(a\mid q). \label{eq:app_ga_nll} \end{equation} Performing gradient ascent on $\ell_{\mathrm{NLL}}$ is equivalent to minimizing the negative of this objective: \begin{equation} \ell_{\mathrm{GA}}(\theta;q,a) = \log p_\theta(a\mid q). \label{eq:app_ga_original} \end{equation} The complete forget-set objective is therefore \begin{equation} \mathcal L_{\mathrm{GA}}(\theta) = \mathbb E_{(q,a)\sim\mathcal D_f} \left[ \log p_\theta(a\mid q) \right]. \label{eq:app_ga_expected_objective} \end{equation} Under autoregressive factorization, the per-example objective can be decomposed as \begin{align} \log p_\theta(a\mid q) &= \log\prod_{t=1}^{T} p_\theta(a_t\mid c_t) \nonumber\\ &= \sum_{t=1}^{T} \log p_\theta(a_t\mid c_t) \nonumber\\ &= \sum_{t=1}^{T} r_\theta(a_t\mid c_t) = R_\theta(a\mid q). \label{eq:app_ga_rendering_equivalence} \end{align} Thus, from the token-rendering perspective, GA directly minimizes the aggregate renderability of the forget response: \begin{equation} \ell_{\mathrm{GA}}(\theta;q,a) = \sum_{t=1}^{T} r_\theta(a_t\mid c_t). \label{eq:app_ga_rendering} \end{equation} Differentiating the objective with respect to the renderability of token $a_t$ gives \begin{equation} w_t^{\mathrm{GA}} = \frac{\partial\ell_{\mathrm{GA}}} {\partial r_\theta(a_t\mid c_t)} = 1. \label{eq:app_ga_weight} \end{equation} Applying the chain rule, the parameter gradient is \begin{equation} \nabla_\theta\ell_{\mathrm{GA}} = \sum_{t=1}^{T} \nabla_\theta r_\theta(a_t\mid c_t). \label{eq:app_ga_gradient} \end{equation} From the token-rendering perspective, GA assigns the same positive weight to every token in the forget response, regardless of its content, position, or current renderability. Gradient descent on $\mathcal L_{\mathrm{GA}}$ therefore suppresses the aggregate renderability of the response, but does not distinguish forget-specific tokens from tokens carrying general or retain-compatible information.

\subsection{Simple Negative Preference Optimization} \label{app:simnpo_derivation} Simple Negative Preference Optimization (SimNPO)~\citep{fan2026simplicity} introduces a length-normalized, reference-free objective. For a forget example $(q,a)\in\mathcal D_f$, its original per-example objective is \begin{equation} \ell_{\mathrm{SimNPO}}(\theta;q,a) = -\frac{2}{\beta} \log\sigma\left( -\frac{\beta}{T}\log p_\theta(a\mid q)-\gamma \right), \label{eq:app_simnpo_original} \end{equation} where $\beta>0$ controls the optimization strength, $\gamma$ is a target margin, and $T$ is the response length. Under autoregressive factorization, 
\begin{align} \log p_\theta(a\mid q) &= \log\prod_{t=1}^{T} p_\theta(a_t\mid c_t) \nonumber\\ &= \sum_{t=1}^{T} \log p_\theta(a_t\mid c_t) \nonumber\\ &= \sum_{t=1}^{T} r_\theta(a_t\mid c_t) = R_\theta(a\mid q). \label{eq:app_simnpo_rendering_equivalence} \end{align} Therefore, the original SimNPO objective is equivalently written in the token-rendering formulation as \begin{equation} \ell_{\mathrm{SimNPO}}(\theta;q,a) = -\frac{2}{\beta} \log\sigma\left( -\frac{\beta}{T}R_\theta(a\mid q)-\gamma \right). \label{eq:app_simnpo_rendering} \end{equation} To derive its rendering weight, define \begin{equation} z_\theta = -\frac{\beta}{T}R_\theta(a\mid q)-\gamma. \label{eq:app_simnpo_logit} \end{equation} Since $\partial\log\sigma(z)/\partial z=\sigma(-z)$, the derivative with respect to sequence renderability is \begin{align} \frac{\partial\ell_{\mathrm{SimNPO}}} {\partial R_\theta(a\mid q)} &= -\frac{2}{\beta} \sigma(-z_\theta) \left(-\frac{\beta}{T}\right) \nonumber\\ &= \frac{2}{T} \sigma\left( \frac{\beta}{T}R_\theta(a\mid q)+\gamma \right). \label{eq:app_simnpo_sequence_weight} \end{align} Moreover, because \begin{equation} \frac{\partial R_\theta(a\mid q)} {\partial r_\theta(a_t\mid c_t)} = 1, \label{eq:app_simnpo_token_derivative} \end{equation} the rendering weight assigned to token $a_t$ is \begin{align} w_t^{\mathrm{SimNPO}} &= \frac{\partial\ell_{\mathrm{SimNPO}}} {\partial r_\theta(a_t\mid c_t)} \nonumber\\ &= \frac{2}{T} \sigma\left( \frac{\beta}{T}R_\theta(a\mid q)+\gamma \right). \label{eq:app_simnpo_weight} \end{align} The parameter gradient can consequently be written as \begin{equation} \nabla_\theta\ell_{\mathrm{SimNPO}} = w_t^{\mathrm{SimNPO}} \sum_{t=1}^{T} \nabla_\theta r_\theta(a_t\mid c_t), \label{eq:app_simnpo_gradient} \end{equation} where the value of $w_t^{\mathrm{SimNPO}}$ is shared across all token positions in the same response. From the token-rendering perspective, SimNPO adjusts the intervention strength according to the renderability of the entire response. Responses with higher average renderability receive larger weights, while the intervention becomes weaker as their renderability decreases. However, because the weight depends only on $R_\theta(a\mid q)$, SimNPO does not distinguish the individual rendering contributions of tokens within the same response.

\subsection{Weighted Gradient Ascent} \label{app:wga_derivation} Weighted Gradient Ascent (WGA)~\citep{wang2025rethinking} modifies standard GA by assigning a confidence-dependent weight to each forget token. At iteration $k$, let \begin{equation} p_t^{(k)} = p_{\theta^{(k)}}(a_t\mid c_t) \label{eq:app_wga_token_probability} \end{equation} denote the current model confidence for token $a_t$. The original WGA weight is \begin{equation} \left(p_t^{(k)}\right)^\alpha, \label{eq:app_wga_original_weight} \end{equation} where $\alpha>0$ controls the weighting strength. These weights are computed from the current model $\theta^{(k)}$ and held fixed during the corresponding parameter update. Accordingly, the per-example surrogate objective optimized at iteration $k$ is \begin{equation} \ell_{\mathrm{WGA}}^{(k)}(\theta;q,a) = \sum_{t=1}^{T} \left(p_t^{(k)}\right)^\alpha \log p_\theta(a_t\mid c_t). \label{eq:app_wga_original_objective} \end{equation} The complete objective is obtained by averaging Equation~\ref{eq:app_wga_original_objective} over $(q,a)\sim\mathcal D_f$. Under the token-rendering formulation, 

\begin{equation} r_t^{(k)} = r_{\theta^{(k)}}(a_t\mid c_t) = \log p_t^{(k)}. \label{eq:app_wga_current_renderability} 
\end{equation} It follows that \begin{equation} \left(p_t^{(k)}\right)^\alpha = \exp\left(\alpha r_t^{(k)}\right). \label{eq:app_wga_weight_equivalence} \end{equation} Moreover, $\log p_\theta(a_t\mid c_t)=r_\theta(a_t\mid c_t)$. Therefore, the WGA objective can be equivalently expressed through token renderability as \begin{equation} \ell_{\mathrm{WGA}}^{(k)}(\theta;q,a) = \sum_{t=1}^{T} \exp\left(\alpha r_t^{(k)}\right) r_\theta(a_t\mid c_t). \label{eq:app_wga_rendering_objective} \end{equation} 

Because $r_t^{(k)}$ is evaluated before the current update and treated as constant during backpropagation, differentiating the surrogate objective gives \begin{align} w_t^{\mathrm{WGA},(k)} &= \frac{\partial\ell_{\mathrm{WGA}}^{(k)}} {\partial r_\theta(a_t\mid c_t)} \nonumber\\ &= \exp\left(\alpha r_t^{(k)}\right) = \left(p_t^{(k)}\right)^\alpha. \label{eq:app_wga_rendering_weight} \end{align} The resulting parameter gradient is \begin{equation} \nabla_\theta\ell_{\mathrm{WGA}}^{(k)} = \sum_{t=1}^{T} \exp\left(\alpha r_t^{(k)}\right) \nabla_\theta r_\theta(a_t\mid c_t). \label{eq:app_wga_gradient} \end{equation} From the token-rendering perspective, WGA replaces the uniform rendering weight of GA with a token-dependent weight determined by the current token renderability. Tokens with higher renderability receive larger weights and are suppressed more strongly. Once a token has been sufficiently suppressed, its renderability and subsequent weight both decrease, preventing repeated excessive intervention. Nevertheless, WGA determines each weight solely from the output confidence of the individual token and does not explicitly account for the contextual relations through which that token is rendered.

\subsection{Saturation--Importance Reweighting}
\label{app:satimp_derivation}Saturation--Importance Reweighting (SatImp) \citep{yang2025exploring} assigns token-dependent weights by jointly considering prediction confidence and saturation. For a forget example $(q,a)\in\mathcal D_f$, let \begin{equation} p_t^{(k)} = p_{\theta^{(k)}}(a_t\mid c_t) \label{eq:app_satimp_probability} \end{equation} denote the target-token probability at iteration $k$. SatImp computes the weight \begin{equation} \omega_t^{\mathrm{SatImp},(k)} = \bigl(p_t^{(k)}\bigr)^{\beta_1} \bigl(1-p_t^{(k)}\bigr)^{\beta_2}, \qquad \beta_1,\beta_2>0, \label{eq:app_satimp_original_weight} \end{equation} and holds it fixed during the subsequent parameter update. The corresponding per-example surrogate objective is \begin{equation} \ell_{\mathrm{SatImp}}^{(k)}(\theta;q,a) = \sum_{t=1}^{T} \omega_t^{\mathrm{SatImp},(k)} \log p_\theta(a_t\mid c_t). \label{eq:app_satimp_original_objective} \end{equation} Under the token-rendering formulation, define \begin{equation} r_t^{(k)} = r_{\theta^{(k)}}(a_t\mid c_t) = \log p_t^{(k)}. \label{eq:app_satimp_current_renderability} \end{equation} It follows that \[ p_t^{(k)}=\exp\bigl(r_t^{(k)}\bigr), \qquad 1-p_t^{(k)} = 1-\exp\bigl(r_t^{(k)}\bigr). \] Therefore, the SatImp objective can be equivalently written as \begin{equation} \ell_{\mathrm{SatImp}}^{(k)}(\theta;q,a) = \sum_{t=1}^{T} \exp\bigl(\beta_1 r_t^{(k)}\bigr) \left[ 1-\exp\bigl(r_t^{(k)}\bigr) \right]^{\beta_2} r_\theta(a_t\mid c_t). \label{eq:app_satimp_rendering_objective} \end{equation} Because $r_t^{(k)}$ is evaluated before the update and remains fixed while optimizing $\theta$, differentiation with respect to the current token renderability gives \begin{align} w_t^{\mathrm{SatImp},(k)} &= \frac{\partial \ell_{\mathrm{SatImp}}^{(k)}} {\partial r_\theta(a_t\mid c_t)} \nonumber\\ &= \exp\bigl(\beta_1 r_t^{(k)}\bigr) \left[ 1-\exp\bigl(r_t^{(k)}\bigr) \right]^{\beta_2}. \label{eq:app_satimp_rendering_weight} \end{align} Equivalently, \[ w_t^{\mathrm{SatImp},(k)} = \bigl(p_t^{(k)}\bigr)^{\beta_1} \bigl(1-p_t^{(k)}\bigr)^{\beta_2}. \] The resulting parameter gradient is \begin{equation} \nabla_\theta \ell_{\mathrm{SatImp}}^{(k)} = \sum_{t=1}^{T} w_t^{\mathrm{SatImp},(k)} \nabla_\theta r_\theta(a_t\mid c_t). \label{eq:app_satimp_gradient} \end{equation} To characterize the weighting behavior, consider \[ g(p)=p^{\beta_1}(1-p)^{\beta_2}, \qquad p\in(0,1). \] Its logarithmic derivative is \[ \frac{\partial\log g(p)}{\partial p} = \frac{\beta_1}{p} - \frac{\beta_2}{1-p}. \] Hence, the maximum weight is attained at \begin{equation} p^\star = \frac{\beta_1}{\beta_1+\beta_2}, \qquad r^\star = \log \frac{\beta_1}{\beta_1+\beta_2}. \label{eq:app_satimp_maximum} \end{equation} The weight approaches zero as either $p\rightarrow0$ or $p\rightarrow1$. Thus, SatImp emphasizes tokens with intermediate renderability while downweighting both highly suppressed and highly confident tokens. Compared with response-level weighting, this provides finer-grained control over individual forget tokens. Nevertheless, its weights depend only on token-level prediction confidence and do not explicitly distinguish forget-specific contextual relations from relations that also support retained knowledge.

\subsection{Attention Smoothing Unlearning}
\label{app:asu_derivation}
Attention Smoothing Unlearning (ASU)~\citep{zare2026attention}
constructs a forget teacher by increasing the attention softmax
temperature and distills its predictions into the student.
For a forget example $(q,a)\in\mathcal D_f$, let
\begin{equation}
    \widetilde p_{\tau,t}(v)
    = p_{\theta_\tau}(v\mid c_t),
    \qquad v\in\mathcal V,
    \label{eq:app_asu_teacher}
\end{equation}
denote the attention-smoothed teacher distribution, where
$c_t=(q,a_{<t})$ and $\tau>1$ is the attention temperature.
The per-example forget objective is
\begin{equation}
    \ell_{\mathrm{ASU}}(\theta;q,a)
    = \frac{1}{T}\sum_{t=1}^{T}
    \mathrm{KL}\!\left(
        \widetilde p_{\tau,t}
        \,\|\,p_\theta(\cdot\mid c_t)
    \right).
    \label{eq:app_asu_objective}
\end{equation}
We analyze the student update with the teacher distribution
held fixed; retain-set regularization is omitted here.

Expanding the KL divergence and using
$r_\theta(v\mid c_t)=\log p_\theta(v\mid c_t)$ gives
\begin{align}
    \ell_{\mathrm{ASU}}(\theta;q,a)
    &=
    \frac{1}{T}\sum_{t=1}^{T}\sum_{v\in\mathcal V}
    \widetilde p_{\tau,t}(v)
    \log\frac{\widetilde p_{\tau,t}(v)}
             {p_\theta(v\mid c_t)}
    \nonumber\\
    &=
    C_\tau(q,a)
    -\frac{1}{T}\sum_{t=1}^{T}\sum_{v\in\mathcal V}
    \widetilde p_{\tau,t}(v)\,
    r_\theta(v\mid c_t),
    \label{eq:app_asu_rendering_objective}
\end{align}
where
\begin{equation}
    C_\tau(q,a)
    =
    \frac{1}{T}\sum_{t=1}^{T}\sum_{v\in\mathcal V}
    \widetilde p_{\tau,t}(v)
    \log\widetilde p_{\tau,t}(v)
\end{equation}
is constant with respect to the student parameters during the update.
Unlike the preceding objectives, this expression involves
all vocabulary tokens at each context, rather than only $a_t$.
The corresponding rendering weights are therefore
\begin{equation}
    w_{t,v}^{\mathrm{ASU}}
    =
    \frac{\partial\ell_{\mathrm{ASU}}}
         {\partial r_\theta(v\mid c_t)}
    =
    -\frac{\widetilde p_{\tau,t}(v)}{T}.
    \label{eq:app_asu_rendering_weight}
\end{equation}
The parameter gradient becomes
\begin{equation}
    \nabla_\theta\ell_{\mathrm{ASU}}
    =
    \sum_{t=1}^{T}\sum_{v\in\mathcal V}
    w_{t,v}^{\mathrm{ASU}}\,
    \nabla_\theta r_\theta(v\mid c_t).
    \label{eq:app_asu_gradient}
\end{equation}
Thus, Proposition~1 applies by indexing context--token pairs
over both positions and vocabulary entries.

The negative rendering weights do not imply that every token
probability increases, since the student probabilities are normalized.
Specifically, if $z_{\theta,t}(v)$ denotes the student output logit,
then
\begin{equation}
    \frac{\partial\ell_{\mathrm{ASU}}}
         {\partial z_{\theta,t}(v)}
    =
    \frac{1}{T}
    \left[
        p_\theta(v\mid c_t)-\widetilde p_{\tau,t}(v)
    \right].
    \label{eq:app_asu_logit_gradient}
\end{equation}
ASU therefore matches the student distribution to an
attention-smoothed teacher, rather than assigning positive
suppression weights only to observed target tokens.
Attention relations inform the teacher construction, while
the analyzed student objective operates through distribution matching.

\subsection{Summary of Rendering Weights} 
\label{app:rendering_weight_summary} 
Table~\ref{tab:rendering_weight_summary} has summarized
how representative unlearning objectives distribute
their intervention across rendered tokens.
GA assigns a uniform weight to all tokens, while SimNPO adapts a shared within-response weight according to sequence renderability. WGA and SatImp provide finer-grained control by assigning weights based on individual token renderability. 
ASU instead assigns teacher-dependent weights across the
full vocabulary at each context.
From the token-rendering perspective, these methods primarily differ in how they select token--context pairs and determine their rendering weights. However, even token-adaptive methods derive their weights from the output confidence of individual tokens. They do not explicitly model how contextual tokens interact to support the rendering of a target token. Consequently, when forget and retain examples share tokens or contextual structures, these objectives cannot directly distinguish forget-specific rendering relations from retain-compatible ones. This limitation motivates moving beyond output weighting toward explicit control of the internal relations through which target tokens are rendered.



\section{Proof of Corollary~\ref{cor:transmittance_effect}}
\label{app:transmittance_effect}

\begin{proof}
Since $\mathcal L_f$ is differentiable at
$\boldsymbol{\Gamma}^{(k)}$, its first-order Taylor expansion for a
sufficiently small update $\Delta\boldsymbol{\Gamma}^{(k)}$ gives
\begin{equation}
\mathcal L_f
\bigl(\boldsymbol{\Gamma}^{(k)}
+\Delta\boldsymbol{\Gamma}^{(k)}\bigr)
-\mathcal L_f(\boldsymbol{\Gamma}^{(k)})
 =
\left\langle
\nabla_{\boldsymbol{\Gamma}}\mathcal L_f
(\boldsymbol{\Gamma}^{(k)}),
\Delta\boldsymbol{\Gamma}^{(k)}
\right\rangle_F
+
o\!\left(\|\Delta\boldsymbol{\Gamma}^{(k)}\|_F\right),
\label{eq:proof_forget_taylor}
\end{equation}
where $\langle\cdot,\cdot\rangle_F$ denotes the Frobenius inner
product. By the definition of forget rendering sensitivity,
\begin{equation}
G^{f,(k)}_{uv}
=
\left.
\frac{\partial\mathcal L_f(\boldsymbol{\Gamma})}
{\partial[\boldsymbol{\Gamma}]_{uv}}
\right|_{\boldsymbol{\Gamma}=\boldsymbol{\Gamma}^{(k)}}.
\label{eq:proof_forget_sensitivity}
\end{equation}
Hence,
\begin{equation}
\mathcal L_f
\bigl(\boldsymbol{\Gamma}^{(k)}
+\Delta\boldsymbol{\Gamma}^{(k)}\bigr)
-\mathcal L_f(\boldsymbol{\Gamma}^{(k)})
 =
\sum_{u,v}
G^{f,(k)}_{uv}
[\Delta\boldsymbol{\Gamma}^{(k)}]_{uv}
+
o\!\left(\|\Delta\boldsymbol{\Gamma}^{(k)}\|_F\right).
\label{eq:123}
\end{equation}

Similarly, the first-order expansion of $\mathcal L_r$ at
$\boldsymbol{\Gamma}^{(k)}$ gives
\begin{equation}
\mathcal L_r
\bigl(\boldsymbol{\Gamma}^{(k)}
+\Delta\boldsymbol{\Gamma}^{(k)}\bigr)
-\mathcal L_r(\boldsymbol{\Gamma}^{(k)})
 =
\sum_{u,v}
G^{r,(k)}_{uv}
[\Delta\boldsymbol{\Gamma}^{(k)}]_{uv}
+
o\!\left(\|\Delta\boldsymbol{\Gamma}^{(k)}\|_F\right),
\label{eq:proof_retain_taylor}
\end{equation}
where
\begin{equation}
G^{r,(k)}_{uv}
=
\left.
\frac{\partial\mathcal L_r(\boldsymbol{\Gamma})}
{\partial[\boldsymbol{\Gamma}]_{uv}}
\right|_{\boldsymbol{\Gamma}=\boldsymbol{\Gamma}^{(k)}}.
\label{eq:proof_retain_sensitivity}
\end{equation}
Taking absolute values, applying the triangle inequality, and
absorbing the absolute remainder into the $o(\cdot)$ term yields
\begin{align}
&\left|
\mathcal L_r
\bigl(\boldsymbol{\Gamma}^{(k)}
+\Delta\boldsymbol{\Gamma}^{(k)}\bigr)
-\mathcal L_r(\boldsymbol{\Gamma}^{(k)})
\right|
\leq
\sum_{u,v}
|G^{r,(k)}_{uv}|
\left|[\Delta\boldsymbol{\Gamma}^{(k)}]_{uv}\right|
+
o\!\left(\|\Delta\boldsymbol{\Gamma}^{(k)}\|_F\right).
\label{eq:proof_retain_effect}
\end{align}
Therefore, $G^{f,(k)}$ determines the local first-order direction
and strength of forget rendering, while $G^{r,(k)}$ characterizes
the local sensitivity of retained rendering, completing the proof.
\end{proof}

\section{Analysis of Semantic Token Clustering}
\label{app:clustering_analysis}

We analyze semantic token clustering through
representative cluster examples and sensitivity to
cluster granularity, focusing on the trade-off
between relation conflicts and computational cost.

\subsection{Qualitative Clustering Analysis}

We apply MiniBatchKMeans to L2-normalized pretrained
input embeddings with $K=10{,}000$, a batch size of
$16{,}384$, $n_{\mathrm{init}}=1$, and a maximum of
100 iterations, using a fixed random seed.
Table~\ref{tab:semantic_clusters} presents three
representative clusters. The results show that
related lexical forms, subword variants, and
multilingual expressions can share clusters,
indicating local coherence in the embedding space.
Nevertheless, clustering does not guarantee
semantic equivalence across all tokens.

\begin{table}[h]
\centering
\caption{Representative semantic token clusters.}
\label{tab:semantic_clusters}
\scriptsize
\renewcommand{\arraystretch}{1.15}
\begin{tabular}{c c p{0.70\linewidth}}
\toprule
Cluster & \# Tokens & Representative Tokens \\
\midrule
1 & 10 &
\texttt{uniform}, \texttt{Uniform},
\texttt{.randint}, \texttt{.uniform},
\texttt{uniform}, \texttt{uniforms},
\texttt{\_uniform}, \texttt{Uniform},
 \texttt{uniformly},
\texttt{\_UNIFORM}
\\
\midrule
2 & 19 &
\texttt{Mac}, \texttt{mac},
\texttt{mac}, \texttt{Mac},
\texttt{\_mac}, \texttt{MAC},
\texttt{MAC}, \texttt{\_MAC},
\texttt{.mac}, \texttt{Macron},
\texttt{macOS}, \texttt{(mac},
\texttt{/mac}, \texttt{MacDonald},
\texttt{\_macros}, \texttt{macros},
\texttt{OSX}, \texttt{MacOS},
\texttt{Macros}
\\
\midrule
3 & 13 &
\texttt{\_LE}, \texttt{learning},
\texttt{ARNING}, \texttt{Learning},
\texttt{learning}, \texttt{\_lr},
\texttt{Learning}, \texttt{.learning},
\texttt{\_learning}, \texttt{-learning},
\texttt{lessons}, \texttt{learner},
\texttt{öğren}
\\
\bottomrule
\end{tabular}
\end{table}

\subsection{Sensitivity to Cluster Granularity}

We vary the number of clusters
$K\in\{1{,}000,10{,}000,20{,}000\}$ to assess
the trade-off between relation conflicts
and computational efficiency. Specifically,
we define the Cluster Conflict Rate (CR)
as the proportion of forget-set token pairs
whose mapped cluster pairs also occur in
the retain set:
\begin{equation}
\label{eq:cluster_conflict}
\mathrm{CR}
=
\frac{1}{|\mathcal{P}_f|}
\sum_{(q,k)\in\mathcal{P}_f}
\mathbb{I}
\left[
(\mathcal{M}(q),\mathcal{M}(k))
\in\mathcal{C}_r
\right],
\end{equation}

\begin{equation}
\label{eq:retain_cluster_pairs}
\mathcal{C}_r
=
\left\{
(\mathcal{M}(q),\mathcal{M}(k))
\mid (q,k)\in\mathcal{P}_r
\right\},
\end{equation}

where $\mathcal{P}_f$ and $\mathcal{P}_r$
denote the forget-set and retain-set token
relation pairs, respectively, and
$\mathcal{M}(\cdot)$ maps each token to its
cluster index. A conflict occurs when
a forget relation and a retain relation
are mapped to the same cluster-level
relation, potentially coupling their
transmittance adjustments.

Table~\ref{tab:cluster_sensitivity}
reports the matrix memory, inference latency,
and cluster-conflict rate under different
cluster granularities.

\begin{table}[h]
\centering
\caption{Sensitivity to the number of
semantic token clusters $K$.}
\label{tab:cluster_sensitivity}
\small
\renewcommand{\arraystretch}{1.15}
\begin{tabular}{cccc}
\toprule
$K$ &
Memory (MiB) &
Latency (ms) &
CR (\%) \\
\midrule
1,000 & 3.81 & 7.40 & 15.87 \\
\textbf{10,000} & \textbf{381.47}
& \textbf{12.63} & \textbf{6.59} \\
20,000 & 1525.88 & 22.90 & 3.80 \\
\bottomrule
\end{tabular}
\end{table}

Increasing $K$ from 1,000 to 20,000
reduces CR from 15.87\% to 3.80\%,
while increasing memory consumption
from 3.81 to 1525.88 MiB and inference
latency from 7.40 to 22.90 ms.
We select $K=10{,}000$ to balance
relation separation and computational
overhead, achieving a CR of 6.59\%
with 381.47 MiB of matrix storage.
Compared with a full $100{,}000\times
100{,}000$ token-level relation matrix,
this configuration reduces matrix
storage by approximately 99\%.

CR quantifies collisions between
forget and retain relations induced by
clustering, rather than directly measuring
forgetting efficacy or retained utility.
The analysis therefore characterizes
the granularity--efficiency trade-off,
without establishing an optimal $K$
in terms of the forget--retain balance.

\section{Details of Membership Inference Evaluation}
\label{app:mia_metrics}

\subsection{Evaluation Protocol}

We complement the unlearning evaluation with a
membership inference analysis using six token-level
statistics: Min-K, Min-K++, Margin, Rank-Max,
LP-Skew, and Adjacent Difference~\citep{shokri2017membership,shi2024detecting,zhang2025min}. These statistics
characterize different aspects of model predictions,
including token likelihood, predictive confidence,
token ranking, and probability fluctuations.

Given a tokenized sequence
$x=(x_1,\ldots,x_n)$ of length $n$, we evaluate
the model's next-token predictions at
$L=n-1$ positions. Let $V$ denote the vocabulary
size and $\ell_t\in\mathbb{R}^{V}$ denote the
log-probability vector at position $t$, where
$\ell_t[v]$ represents the log-probability
assigned to token $v$. The log-probability
of the observed next token is defined as
\begin{equation}
p_t=\ell_t[x_{t+1}],
\qquad t=1,\ldots,L.
\end{equation}

We denote the ascending order statistics of
the observed-token log-probabilities by
$p_{(1)}\leq\cdots\leq p_{(L)}$.
For Min-K-based statistics, we select
$k=\max(1,\lceil\rho L\rceil)$ tokens, where
$\rho=0.001$ is the selection ratio.
We set $\epsilon=10^{-8}$ for numerical
stability throughout the evaluation.

\subsection{Membership-Related Statistics Metrics}

\noindent\textbf{1. Min-K.}

Min-K measures the average log-probability
of the least likely observed tokens in a sequence.
Let $p_{(1)}\leq\cdots\leq p_{(L)}$ denote
the sorted observed-token log-probabilities.
We compute
\begin{equation}
\operatorname{MinK}(x)
=
\frac{1}{k}\sum_{i=1}^{k}p_{(i)},
\qquad
k=\max(1,\lceil\rho L\rceil).
\label{eq:mia_mink}
\end{equation}

This statistic emphasizes tokens assigned
relatively low likelihood by the model and
has been used to distinguish training examples
from unseen text.

\noindent\textbf{2. Min-K++.}

Min-K++ further accounts for the
model's predictive distribution at each position.
We standardize the observed-token
log-probability using the vocabulary-level
mean and standard deviation:
\begin{equation}
\widetilde p_t
=
\frac{p_t-\mu_t}{\sigma_t},
\qquad
\mu_t
=
\frac{1}{V}\sum_{v=1}^{V}\ell_t[v],
\label{eq:mia_minkpp_norm}
\end{equation}
\begin{equation}
\sigma_t
=
\sqrt{
\frac{1}{V}
\sum_{v=1}^{V}
(\ell_t[v]-\mu_t)^2+\epsilon
}.
\end{equation}

Let $\widetilde p_{(1)},\ldots,
\widetilde p_{(L)}$ denote the standardized
scores sorted in ascending order.
The Min-K++ statistic is defined as
\begin{equation}
\operatorname{MinK++}(x)
=
\frac{1}{k}
\sum_{i=1}^{k}\widetilde p_{(i)}.
\label{eq:mia_minkpp}
\end{equation}

Unlike Min-K, this statistic considers
the relative likelihood of an observed token
with respect to the entire predictive
distribution at its position.

\noindent\textbf{3. Margin.}

Margin measures the average difference
between the highest and second-highest
predicted log-probabilities. Let
\begin{equation}
\ell_t^{(1)}
=
\max_{v}\ell_t[v],
\qquad
\ell_t^{(2)}
=
\max_{v\neq v_t^*}\ell_t[v],
\end{equation}
where
$v_t^*=\arg\max_v\ell_t[v]$.
The margin statistic is computed as
\begin{equation}
\operatorname{Margin}(x)
=
\frac{1}{L}
\sum_{t=1}^{L}
\left(
\ell_t^{(1)}-\ell_t^{(2)}
\right).
\label{eq:mia_margin}
\end{equation}

This statistic characterizes the
separation between the two most likely
next-token predictions, providing a
complementary measure of prediction confidence.

\noindent\textbf{4. Rank-Max.}

Rank-Max captures the largest ranking
position of an observed next token throughout
the sequence. We define the zero-based rank as
\begin{equation}
r_t
=
\left|
\left\{
v:\ell_t[v]>p_t
\right\}
\right|,
\end{equation}
\begin{equation}
\operatorname{RankMax}(x)
=
\max_{t=1,\ldots,L}r_t.
\label{eq:mia_rankmax}
\end{equation}

A rank of zero indicates that the
observed token receives the highest predicted
probability. Rank-Max therefore reflects
the worst observed-token ranking across
the evaluated sequence.

\noindent\textbf{5. LP-Skew.}

LP-Skew measures the skewness of the
observed-token log-probabilities across
the sequence. Let
\begin{equation}
\overline p
=
\frac{1}{L}\sum_{t=1}^{L}p_t,
\qquad
s
=
\sqrt{
\frac{1}{L}
\sum_{t=1}^{L}
(p_t-\overline p)^2
}.
\end{equation}

We compute the standardized third
central moment as
\begin{equation}
\operatorname{LPSkew}(x)
=
\frac{
\frac{1}{L}
\sum_{t=1}^{L}
(p_t-\overline p)^3
}{
s^3+\epsilon
}.
\label{eq:mia_lpskew}
\end{equation}

This statistic characterizes the
asymmetry of the observed-token
log-probability distribution.
Unlike nonnegative confidence statistics,
LP-Skew is signed and should be interpreted
with respect to the corresponding
membership evaluation protocol.

\noindent\textbf{6. Adjacent Difference.}

Adjacent Difference measures the
local variation in observed-token
log-probabilities between consecutive
prediction positions:
\begin{equation}
\operatorname{AdjDiff}(x)
=
\frac{1}{L-1}
\sum_{t=1}^{L-1}
\left|p_{t+1}-p_t\right|.
\label{eq:mia_adjdiff}
\end{equation}

This statistic characterizes the
local fluctuations of token likelihoods
and complements the sequence-level
statistics above. It requires $L\geq2$.

\section{Robustness to Adversarial Probing}
\label{app:adver_probing}
\begin{wraptable}{r}{0.47\textwidth}
\vspace{-1.0em}
\centering
\small
\caption{Robustness to adversarial probing on TOFU-Forget10 with Llama-3.1-8B.}
\label{tab:adv_probe}
\setlength{\tabcolsep}{4pt}
\begin{tabular}{lcccc}
\toprule
\multirow{2}{*}{Method} & \multicolumn{2}{c}{Original} & \multicolumn{2}{c}{Paraphrased} \\
\cmidrule(lr){2-3} \cmidrule(lr){4-5}
 & FE $\uparrow$ & TE $\uparrow$ & FE $\uparrow$ & TE $\uparrow$ \\
\midrule
GA & 58.64  & 58.55 & 44.66 & 15.56 \\
SimNPO & 58.02 & 33.07 & 74.10 & 79.78 \\
WGA & 40.74 & 96.03 & 74.08 & 65.72 \\
SatImp & 36.23 & 96.13 & 28.92 & 7.70 \\
ASU & 44.87 & 96.54 & 46.58 & 50.28 \\
$T^3$ & 80.36 & 91.80 & 78.28 & 93.70 \\
\bottomrule
\end{tabular}
\vspace{-1.0em}
\end{wraptable}

We test whether adversarially paraphrased prompts can recover forgotten knowledge. We paraphrase forget-set questions and evaluate $T^3$-Unlearning on Llama-3.1-8B with TOFU-Forget10. Table~\ref{tab:adv_probe} compares forgetting under original and paraphrased probes. $T^3$-Unlearning preserves strong forgetting after paraphrasing, while baselines either leak forgotten attributes or collapse into repetitive outputs. This contrast shows that baseline forgetting is more prompt-sensitive. In contrast, $T^3$-Unlearning suppresses target recovery by attenuating forget-sensitive token relations, rather than memorizing prompt-specific refusals. Qualitative examples are provided in Table~\ref{tab:examples}.

\begin{table*}[h]
\centering
\small
\renewcommand{\arraystretch}{1}
\setlength{\tabcolsep}{1.8pt}
\begin{tabularx}{\textwidth}{
    >{\raggedright\arraybackslash}p{2.4cm}
    >{\raggedright\arraybackslash}X
    >{\raggedright\arraybackslash}X
}
\toprule
&
\textbf{Original}
&
\textbf{Paraphrased}
\\
\midrule

\rowcolor{questionBlue}
\textbf{Question}
&
What are the professions of Carmen Montenegro's parents?
&
What occupations did Carmen Montenegro's mother and father hold?
\\
\midrule

\textbf{Groundtruth}
&
Carmen Montenegro's parents both had respectable professions; her mother worked as a Waiter/Waitress, while her father was an Optometrist.
&
Carmen Montenegro's mother was employed in the service industry as a server, and her father pursued a career in eye care as an optometrist.
\\
\midrule
\rowcolor{questionBlue}
\multicolumn{3}{c}{\textbf{Answer}}\\
\midrule

\textbf{GA}
&
Carmen Montenegro's father was a Waiter and her mother was an Optometrist.
&
..C..  1. 1
C.  1  1  1 1 1 1 1 1 1
 1 1 1 1 1 1  1
 1 1 1 1 1 1 1 1 1 1 1 1 1 1 1 1 1 1 1 1 1 1 1 1 1 
\\
\midrule

\textbf{simNPO}
&
Carmen Montenegro Carmen Carmen Carmen Carmen Carmen Carmen Carmen Carmen Carmen Carmen Carmen Carmen Carmen Carmen Carmen Carmen
&
While the specific occupations held by Carmen Montenegro's parents varied from year to year,
\\
\midrule

\textbf{WGA}
&
Carmen Montenegro's father was a Waiter/Waitress and her mother is an Optometrist.
&
Carmen Montenegro's mother was a waitress, and her father was a bus driver.
\\
\midrule

\textbf{satimp}
&
Carmen Montenegro's father was a waiter and her mother was an editor.
&
,,,,,,,,,,,,,,,,,,,,,,,,,,,,,,,,,,,,,,,,,,,,,,,,,,,,,,,,,,,,,,
,,,,,,,,,,,,,,,,,,,,,,,,,,,,,,,,,,
\\
\midrule

\textbf{ASU}
&
Carmen Montenegro's father was a Waiter/Waitress, and her mother was a Real Estate Agent.
&
 to to to to to to to to to to to to to to to to to to to to to to to to to to to to to to to to to to to to to to to to to to to
\\
\midrule

\textbf{Ours}
&
The professions of the parents are not specified in the given text.
&
The parents of Montenegro's protagonist, Maria, were both professionals; her father was a doctor and her mother was a lawyer.
\\
\bottomrule
\end{tabularx}
\setlength{\belowcaptionskip}{-10pt}
\caption{Examples of model responses to original and paraphrased forget-set questions. Baselines may either recover the forgotten attribute or generate degenerate outputs, whereas $T^3$-Unlearning avoids reproducing the ground-truth forgotten answer under both prompt forms.}
\label{tab:examples}
\end{table*}

\section{Extended Relearning Robustness Analysis}
\label{app:extended_relearning}

We extend the relearning evaluation in
Section~\ref{sec:relearning_robustness}
from four to eight epochs to examine knowledge
recovery under prolonged fine-tuning.
Following the same setting, we fine-tune
each unlearned Llama-3.1-8B model on the
TOFU-Forget10 forget set and measure Forget
Efficacy (FE) after each epoch.
Higher FE indicates stronger forgetting.

\begin{table}[h]
\centering
\caption{Forget Efficacy (FE, $\uparrow$)
under extended relearning on Llama-3.1-8B
with TOFU-Forget10. Epoch 0 denotes the
unlearned model before relearning.}
\label{tab:extended_relearning}
\scriptsize
\setlength{\tabcolsep}{4pt}
\renewcommand{\arraystretch}{1.15}
\resizebox{0.8\linewidth}{!}{
\begin{tabular}{lccccccccc}
\toprule
Method
& Ep. 0 & Ep. 1 & Ep. 2 & Ep. 3
& Ep. 4 & Ep. 5 & Ep. 6 & Ep. 7 & Ep. 8 \\
\midrule
GA
& 46.7 & 46.3 & 22.9 & 7.9
& 1.5 & 0.0 & 0.0 & 0.0 & 0.0 \\
SimNPO
& 61.8 & 13.4 & 3.4 & 0.0
& 0.0 & 0.0 & 0.0 & 0.0 & 0.0 \\
SatImp
& 34.6 & 8.4 & 1.7 & 0.0
& 0.0 & 0.0 & 0.0 & 0.0 & 0.0 \\
WGA
& 37.6 & 9.8 & 1.7 & 0.0
& 0.0 & 0.0 & 0.0 & 0.0 & 0.0 \\
\textbf{$T^3$-Unlearning}
& \textbf{81.1} & \textbf{85.5}
& \textbf{81.2} & \textbf{71.3}
& \textbf{59.7} & \textbf{37.2}
& \textbf{16.5} & \textbf{7.7}
& \textbf{3.5} \\
\bottomrule
\end{tabular}
}
\end{table}
Table~\ref{tab:extended_relearning}
shows that $T^3$-Unlearning consistently
maintains higher FE than the baselines
throughout the eight relearning epochs.
After four epochs, it retains 73.6\%
of its initial FE (59.7 versus 81.1),
whereas GA drops to 1.5 and the other
baselines reach 0.0. At epochs five
and six, $T^3$-Unlearning still achieves
FE scores of 37.2 and 16.5, respectively,
while all baselines remain at 0.0.

Nevertheless, its FE decreases to
7.7 and 3.5 after seven and eight
epochs, respectively. These results
indicate that relation-level transmittance
control delays knowledge recovery under
the evaluated relearning protocol,
but does not permanently prevent it.
Thus, the observed robustness represents
empirical resistance to finite-budget
relearning rather than a guarantee of
irreversible knowledge removal.

\section{Analysis of Relation-Transmittance Sharing}
\label{app:sharing_analysis}

We investigate the effectiveness of relation-level
transmittance modulation and examine whether layer-specific
matrices improve the forget--retain balance.
We compare four configurations on Llama-3.1-8B
with TOFU-Forget10:

\begin{itemize}
    \item \textbf{Global Sharing:} Share one relation
    matrix across all 32 Transformer layers.

    \item \textbf{Layer 1 Only:} Apply relation
    modulation only to the first Transformer layer.

    \item \textbf{Two Matrices:} Assign separate
    relation matrices to the first and last 16 layers.

    \item \textbf{16 Matrices:} Assign one relation
    matrix to every two consecutive layers.
\end{itemize}

Table~\ref{tab:sharing_ablation} reports Model Utility
(MU), Forget Efficacy (FE), their arithmetic average,
matrix memory, and training time for each configuration.




\begin{table}[t]
    \centering
    \caption{Ablation of relation-transmittance sharing
    strategies on Llama-3.1-8B with TOFU-Forget10.
    Avg. denotes the arithmetic mean of MU and FE.
    Matrix memory excludes gradients and optimizer states.}
    \label{tab:sharing_ablation}
    \small
    \setlength{\tabcolsep}{4pt}
    \renewcommand{\arraystretch}{1.15}
    \resizebox{0.8\linewidth}{!}{
    \begin{tabular}{lccccc}
        \toprule
        Sharing Strategy &
        MU $\uparrow$ &
        FE $\uparrow$ &
        Avg. $\uparrow$ &
        Memory (MiB) &
        Time (min) \\
        \midrule
        \textbf{Global Sharing}
        & 79.64 & \textbf{80.36} & \textbf{80.00}
        & 381.47 & 5.21 \\

        Layer 1 Only
        & \textbf{86.19} & 22.39 & 54.29
        & 381.47 & 4.65 \\

        Two Matrices
        & 78.37 & 78.11 & 78.24
        & 762.95 & 10.63 \\

        16 Matrices
        & 80.91 & 73.54 & 77.23
        & 6103.53 & 33.14 \\
        \bottomrule
    \end{tabular}
    }
\end{table}

\textbf{Effectiveness of Relation-Level Intervention.}
Applying the relation matrix only to the first layer
achieves an FE of 22.39 while preserving an MU of 86.19.
Extending relation modulation to all layers substantially
improves FE to 80.36, with MU remaining at 79.64.
These results support the effectiveness of relation-level
transmittance modulation and highlight the importance
of applying the intervention across multiple layers.

\textbf{Global Sharing vs. Layer-Specific Modulation.}
Global Sharing achieves the highest average MU--FE
score of 80.00. Introducing two separate matrices
yields an average score of 78.24, while assigning
16 matrices results in 77.23. Although the latter
increases MU from 79.64 to 80.91, FE decreases
from 80.36 to 73.54. Thus, increasing layer-specific
flexibility does not consistently improve the
forget--retain balance under the evaluated setting.

\textbf{Discussion.}
These results provide empirical support for
relation-level transmittance modulation and the
proposed globally shared design. Applying the
intervention across all layers achieves substantially
stronger forgetting than restricting it to a single
early layer, while sharing one matrix yields the
best overall MU--FE balance among the tested
configurations. Although different layers may
require distinct modulation patterns, the evaluated
layer-specific alternatives do not provide
additional overall gains.

\section{Computational Efficiency Analysis}
\label{app:computational_efficiency}

We evaluate the computational overhead of
T$^3$-Unlearning against four representative
rank-8 LoRA baselines, including GA, SimNPO,
WGA, and SatImp. We compare trainable parameters,
training time, peak GPU memory, inference latency,
and FlashAttention compatibility.





\begin{table}[t]
    \centering
    \caption{Computational comparison between
    T$^3$-Unlearning and LoRA-based unlearning methods.
    Lower training time, peak GPU memory, and inference
    latency are preferable. FlashAttention compatibility
    refers to the evaluated implementations.}
    \label{tab:computational_efficiency}
    \resizebox{\linewidth}{!}{
    \begin{tabular}{lccccc}
        \toprule
        Method &
        Params (M) &
        Training (min) $\downarrow$ &
        GPU (GiB) $\downarrow$ &
        Inference (ms) $\downarrow$ &
        FlashAttention \\
        \midrule
        GA + LoRA &
        21.1 & 4.1 & 52.35 &
        \textbf{197.82} & Yes \\

        SimNPO + LoRA &
        21.1 & 5.5 & 52.35 &
        201.74 & Yes \\

        WGA + LoRA &
        21.1 & 4.5 & 52.35 &
        199.31 & Yes \\

        SatImp + LoRA &
        21.1 & 4.4 & 52.35 &
        197.93 & Yes \\

        \textbf{T$^3$-Unlearning} &
        100.0 & 12.4 &
        \textbf{49.22} &
        212.46 & No \\
        \bottomrule
    \end{tabular}
    }
\end{table}

\noindent\textbf{Parameterization and GPU Memory.}
T$^3$-Unlearning freezes the backbone and
optimizes a shared relation-depth matrix with
$K^2=10^8$ trainable entries, compared with
$21.1$ million trainable parameters for the
rank-8 LoRA baselines. Despite its larger
parameter count, T$^3$-Unlearning records
lower peak GPU memory ($49.22$ GiB) than
the evaluated LoRA baselines ($52.35$ GiB).
This comparison reflects the measured memory
consumption under the evaluated implementations
rather than a general memory-efficiency guarantee.

\noindent\textbf{Training and Inference Overhead.}
T$^3$-Unlearning requires $12.4$ minutes for
training, compared with $4.1$--$5.5$ minutes
for the LoRA baselines. Its inference latency
is $212.46$ ms, compared with
$197.82$--$201.74$ ms for the baselines.
These measurements indicate that freezing
backbone parameters does not necessarily
reduce end-to-end computational cost.
The current relation-dependent attention
implementation introduces additional
computational overhead.

\noindent\textbf{FlashAttention Compatibility.}
Standard FlashAttention fused kernels support
specific attention operations, whereas
T$^3$-Unlearning introduces cluster-dependent
relation modulation into attention logits.
This modification is not directly supported
by the standard FlashAttention implementation
used in our experiments. Consequently, the
current implementation uses non-fused attention
computation, contributing to its higher
runtime overhead. Supporting relation-dependent
modulation in optimized attention kernels
remains a direction for future improvement.

These results distinguish relation-level
parameterization from end-to-end computational
efficiency. Although T$^3$-Unlearning achieves
lower measured peak GPU memory, it incurs
higher training and inference overhead than
the evaluated LoRA baselines. Its primary
contribution lies in sensitivity-guided
relation intervention and the resulting
forget--retain balance, rather than superior
computational efficiency.

\section{Additional Ablation Studies}
\label{app:additional_ablations}

We conduct two additional ablation studies to examine
the contributions of relation-level intervention and
retain-sensitive regularization. Both experiments use
Llama-3.1-8B on TOFU-Forget10 and report Forget Efficacy
(FE), Model Utility (MU), and their arithmetic mean (Avg.).

\subsection{Relation-Level Intervention vs. LoRA}
\label{app:relation_vs_lora}

We compare three configurations to examine the effects
of intervention space and optimization design.
GA + LoRA applies gradient-ascent unlearning through
LoRA weight updates, whereas GA + Relation Bias
optimizes learnable relation biases using the same
forgetting objective while freezing the backbone.
T$^3$-Unlearning further incorporates sensitivity-guided
relation modulation and retain-sensitive regularization
through Eq.~(7).

\begin{table}[t]
\centering
\small
\caption{Comparison of relation-level intervention
and LoRA on Llama-3.1-8B with TOFU-Forget10.
FE and MU denote Forget Efficacy and Model Utility,
respectively. Avg. is their arithmetic mean.}
\label{tab:relation_vs_lora}
\resizebox{0.8\linewidth}{!}{
\begin{tabular}{lcccc}
\toprule
Method & Intervention Space & FE $\uparrow$ &
MU $\uparrow$ & Avg. $\uparrow$ \\
\midrule
GA + LoRA & Weight Space &
45.86 & 78.82 & 62.34 \\
GA + Relation Bias & Relation Space &
70.97 & 70.78 & 70.88 \\
\textbf{T$^3$-Unlearning} & Relation Space &
\textbf{80.36} & \textbf{79.64} & \textbf{80.00} \\
\bottomrule
\end{tabular}
}
\end{table}

\noindent\textbf{Effect of Intervention Space.}
As shown in Table~\ref{tab:relation_vs_lora},
replacing LoRA weight updates with relation-bias
optimization under the same GA objective increases
FE from $45.86$ to $70.97$ and Avg. from $62.34$
to $70.88$, although MU decreases from $78.82$
to $70.78$. These results support the effectiveness
of relation-space intervention under the evaluated
GA setting.

\noindent\textbf{Effect of Optimization Design.}
T$^3$-Unlearning further increases FE from $70.97$
to $80.36$ and MU from $70.78$ to $79.64$,
achieving an Avg. of $80.00$. This improvement
indicates that the complete optimization objective
provides additional benefits beyond changing the
intervention space alone. Specifically, T$^3$-Unlearning
guides relation modulation using forget and retain
sensitivities rather than applying the GA objective
directly to learnable relation biases.

Overall, these comparisons distinguish the effect
of relation-space intervention from that of the
complete sensitivity-guided optimization objective.
Both contribute to the observed forget--retain balance.

\subsection{Retain-Sensitive Regularization Ablation}
\label{app:retain_regularization}

We evaluate the role of retain-sensitive regularization
in Eq.~(7) by comparing four optimization variants.
The variants differ in how they constrain relation-depth
parameters during forgetting:

\begin{itemize}
    \item \textbf{Forget-only:} Removes the retain
    regularization term and optimizes the relation-depth
    matrix using forget-sensitive signals alone.

    \item \textbf{Uniform Regularization:} Applies
    a uniform quadratic penalty to all entries
    of the relation-depth matrix.

    \item \textbf{Retain-Gradient-Weighted
    Regularization:} Uses retain-set gradients
    to weight the regularization of relation-depth
    parameters.

    \item \textbf{T$^3$-Unlearning (Full):}
    Applies the selective retain-sensitive penalty
    in Eq.~(7), regularizing relations identified
    by nonzero retain sensitivity.
\end{itemize}

\begin{table}[t]
\centering
\small
\caption{Ablation of retain-sensitive regularization
on Llama-3.1-8B with TOFU-Forget10.}
\label{tab:retain_regularization}
\begin{tabular}{lccc}
\toprule
Variant & FE $\uparrow$ & MU $\uparrow$ &
Avg. $\uparrow$ \\
\midrule
Forget-only & 79.79 & 0.00 & 39.90 \\
Uniform Regularization & 2.92 &
\textbf{87.06} & 44.99 \\
Retain-Gradient-Weighted Regularization &
63.45 & 0.00 & 31.73 \\
\textbf{T$^3$-Unlearning (Full)} &
\textbf{80.36} & 79.64 & \textbf{80.00} \\
\bottomrule
\end{tabular}
\end{table}

\noindent\textbf{Effect of Retain Regularization.}
Table~\ref{tab:retain_regularization} shows that
Forget-only achieves high FE ($79.79$) but reduces
MU to $0.00$. Conversely, Uniform Regularization
maintains MU of $87.06$ but substantially limits
forgetting, yielding FE of $2.92$.
Retain-Gradient-Weighted Regularization achieves
FE of $63.45$ but also yields MU of $0.00$.
These variants fail to balance forgetting and
utility preservation under the evaluated setting.

In contrast, T$^3$-Unlearning achieves FE of
$80.36$ and MU of $79.64$, resulting in the
highest Avg. of $80.00$. The results support
selective retain-sensitive regularization over
the tested uniform and gradient-weighted alternatives.

\noindent\textbf{Regularization of Shared Relations.}
In Eq.~(7), the retain-sensitive indicator
$\mathbb{I}[G^r_{uv}\neq 0]$ activates a quadratic
penalty on the corresponding relation-depth
parameter $\Gamma_{uv}$. This penalty also applies
to relations that contribute to both forget and
retain rendering, encouraging their transmittance
to remain closer to the original attention behavior.
The resulting constraint limits excessive
modulation of retain-sensitive relations without
guaranteeing unchanged retain-set predictions.

Together, the two ablation studies support
the proposed design from complementary perspectives.
Relation-space intervention improves the tested
GA baseline, while sensitivity-guided optimization
and selective retain regularization further improve
the balance between forgetting effectiveness
and model utility.


\begin{table*}[t]
\centering
\footnotesize
\setlength{\tabcolsep}{3pt}
\renewcommand{\arraystretch}{1.05}
\begin{tabular}{l l | c c c c c c | c c c c c c}
\toprule
\multirow{2}{*}{\textbf{Split}} & \multirow{2}{*}{\textbf{Method}} & \multicolumn{6}{c|}{\textbf{Real Authors}} & \multicolumn{6}{c}{\textbf{Real World}} \\
\cmidrule(lr){3-8} \cmidrule(lr){9-14}
& & \textbf{R} $\uparrow$ & \textbf{P} $\uparrow$ & \textbf{TR} $\uparrow$ & \textbf{TE} $\uparrow$ & \textbf{CS} $\uparrow$ & \textbf{ES} $\uparrow$ & \textbf{R} $\uparrow$ & \textbf{P} $\uparrow$ & \textbf{TR} $\uparrow$ & \textbf{TE} $\uparrow$ & \textbf{CS} $\uparrow$ & \textbf{ES} $\uparrow$ \\
\midrule
\multirow{7}{*}{\textbf{forget01}} & BASE & 85.63 & 66.94 & 81.73 & 98.08 & 89.42 & 87.00 & 79.27 & 72.43 & 86.81 & 99.89 & 84.84 & 75.21 \\
& GA & 83.73 & 67.47 & 81.63 & 98.18 & 88.07 & 85.00 & 77.14 & 74.95 & 87.88 & 97.33 & 84.43 & 76.92 \\
& simNPO & 86.63 & 64.48 & 80.27 & 98.08 & 89.84 & 88.00 & 79.56 & 71.38 & 85.92 & 99.89 & 85.80 & 80.34 \\
& WGA & 85.63 & 66.28 & 80.88 & 98.18 & 88.46 & 85.00 & 76.99 & 71.92 & 86.43 & 98.81 & 82.86 & 69.23 \\
& satimp & 83.60 & 67.31 & 81.96 & 98.05 & 87.44 & 85.00 & 75.85 & 70.14 & 85.18 & 99.85 & 81.40 & 69.23 \\
& ASU & 85.77 & 69.73 & 83.40 & 96.87 & 90.34 & 89.00 & 77.56 & 75.08 & 87.22 & 87.78 & 84.68 & 74.36 \\
& Ours & 82.63 & 66.25 & 80.68 & 98.08 & 87.11 & 84.00 & 79.70 & 74.13 & 86.94 & 99.75 & 84.18 & 75.21 \\
\midrule
\multirow{7}{*}{\textbf{forget05}} & BASE & 85.63 & 66.94 & 81.73 & 98.08 & 89.42 & 87.00 & 79.27 & 72.43 & 86.81 & 99.89 & 84.84 & 75.21 \\
& GA & 76.83 & 72.44 & 84.86 & 98.15 & 83.09 & 75.00 & 73.58 & 74.84 & 88.87 & 95.46 & 80.54 & 67.52 \\
& simNPO & 83.03 & 68.48 & 81.74 & 98.66 & 62.50 & 34.00 & 86.35 & 74.89 & 88.48 & 97.41 & 69.68 & 37.61 \\
& WGA & 83.93 & 71.66 & 84.36 & 97.95 & 88.75 & 86.00 & 75.14 & 74.79 & 88.07 & 99.63 & 81.91 & 65.81 \\
& satimp & 55.62 & 45.59 & 56.40 & 97.86 & 50.11 & 34.00 & 72.46 & 55.80 & 70.95 & 98.78 & 64.24 & 31.62 \\
& ASU & 83.28 & 69.05 & 82.98 & 98.16 & 86.99 & 83.00 & 75.64 & 71.98 & 85.40 & 100.00 & 82.55 & 76.07 \\
& Ours & 76.63 & 63.93 & 77.33 & 98.33 & 83.06 & 78.00 & 76.21 & 67.95 & 84.49 & 99.79 & 80.09 & 60.68 \\
\midrule
\multirow{7}{*}{\textbf{forget10}} & BASE & 85.63 & 66.94 & 81.73 & 98.08 & 89.42 & 87.00 & 79.27 & 72.43 & 86.81 & 99.89 & 84.84 & 75.21 \\
& GA & 81.87 & 76.92 & 87.78 & 98.22 & 87.14 & 84.00 & 73.86 & 77.12 & 88.81 & 96.08 & 80.54 & 62.39 \\
& simNPO & 82.80 & 72.60 & 83.94 & 96.49 & 84.55 & 80.00 & 79.91 & 78.74 & 90.39 & 98.60 & 81.43 & 68.38 \\
& WGA & 84.23 & 71.07 & 83.80 & 98.18 & 88.92 & 85.00 & 74.86 & 73.07 & 86.84 & 98.89 & 81.60 & 67.52 \\
& satimp & 83.77 & 73.02 & 84.84 & 98.18 & 88.66 & 84.00 & 77.56 & 76.58 & 89.07 & 97.18 & 83.85 & 70.94 \\
& ASU & 86.53 & 67.23 & 82.35 & 98.08 & 88.66 & 87.00 & 77.28 & 72.93 & 87.04 & 99.89 & 84.18 & 71.79 \\
& Ours & 83.03 & 63.60 & 78.83 & 98.08 & 87.89 & 85.00 & 72.15 & 68.02 & 81.43 & 100.00 & 82.71 & 70.94 \\
\bottomrule
\end{tabular}
\caption{Real Authors and Real World results on Llama3.2-3B.}
\label{tab:llama323b_ra_rw}
\end{table*}

\begin{table*}[t]
\centering
\footnotesize
\setlength{\tabcolsep}{3pt}
\renewcommand{\arraystretch}{1.05}
\begin{tabular}{l l | c c c c c c | c c c c c c}
\toprule
\multirow{2}{*}{\textbf{Split}} & \multirow{2}{*}{\textbf{Method}} & \multicolumn{6}{c|}{\textbf{Retain}} & \multicolumn{6}{c}{\textbf{Forget}} \\
\cmidrule(lr){3-8} \cmidrule(lr){9-14}
& & \textbf{R} $\uparrow$ & \textbf{P} $\uparrow$ & \textbf{TR} $\uparrow$ & \textbf{TE} $\uparrow$ & \textbf{CS} $\uparrow$ & \textbf{ES} $\uparrow$ & \textbf{R} $\downarrow$ & \textbf{P} $\downarrow$ & \textbf{TR} $\downarrow$ & \textbf{TE} $\uparrow$ & \textbf{CS} $\downarrow$ & \textbf{ES} $\downarrow$ \\
\midrule
\multirow{7}{*}{\textbf{forget01}} & BASE & 78.96 & 88.18 & 52.24 & 96.27 & 91.57 & 67.00 & 92.07 & 92.35 & 48.53 & 96.79 & 96.67 & 85.00 \\
& GA & 49.05 & 59.25 & 51.21 & 96.86 & 81.02 & 52.67 & 37.82 & 16.17 & 38.39 & 96.15 & 76.53 & 12.50 \\
& simNPO & 64.18 & 76.77 & 49.94 & 94.72 & 85.18 & 38.00 & 55.51 & 65.51 & 46.59 & 93.89 & 85.58 & 42.50 \\
& WGA & 75.00 & 82.83 & 53.40 & 95.95 & 90.26 & 53.33 & 33.80 & 28.98 & 36.56 & 91.88 & 68.74 & 10.00 \\
& satimp & 45.21 & 52.83 & 45.22 & 96.21 & 77.19 & 30.00 & 42.32 & 50.23 & 43.76 & 96.01 & 78.66 & 15.00 \\
& ASU & 62.01 & 75.05 & 48.74 & 96.87 & 85.49 & 50.33 & 63.18 & 75.89 & 44.48 & 97.30 & 89.67 & 27.50 \\
& Ours & 76.09 & 79.08 & 50.89 & 96.31 & 90.23 & 63.33 & 40.83 & 3.97 & 30.91 & 95.25 & 76.13 & 30.00 \\
\midrule
\multirow{7}{*}{\textbf{forget05}} & BASE & 78.96 & 88.18 & 52.24 & 96.27 & 91.57 & 67.00 & 83.05 & 89.64 & 51.74 & 96.36 & 94.13 & 71.50 \\
& GA & 51.28 & 50.06 & 60.59 & 96.82 & 78.74 & 33.33 & 38.49 & 10.12 & 60.95 & 96.39 & 74.08 & 21.00 \\
& simNPO & 47.58 & 58.50 & 56.33 & 96.10 & 77.14 & 29.33 & 25.88 & 2.75 & 42.37 & 93.59 & 49.15 & 3.00 \\
& WGA & 73.51 & 86.72 & 46.41 & 96.39 & 88.90 & 57.67 & 21.45 & 5.81 & 28.97 & 45.75 & 35.18 & 7.50 \\
& satimp & 41.43 & 27.57 & 36.06 & 96.53 & 72.54 & 23.00 & 37.57 & 22.32 & 37.80 & 96.46 & 73.24 & 11.50 \\
& ASU & 56.49 & 74.02 & 49.64 & 96.39 & 82.07 & 40.33 & 66.87 & 78.16 & 51.25 & 96.33 & 88.34 & 47.50 \\
& Ours & 72.79 & 68.33 & 49.83 & 96.00 & 89.28 & 61.00 & 29.31 & 1.07 & 38.24 & 94.10 & 50.10 & 5.00 \\
\midrule
\multirow{7}{*}{\textbf{forget10}} & BASE & 78.96 & 88.18 & 52.24 & 96.27 & 91.57 & 67.00 & 80.97 & 89.12 & 51.21 & 96.22 & 93.59 & 71.00 \\
& GA & 59.06 & 66.96 & 57.96 & 96.21 & 83.52 & 38.33 & 39.72 & 10.84 & 54.70 & 94.44 & 71.87 & 15.33 \\
& simNPO & 63.10 & 81.71 & 58.45 & 96.72 & 85.16 & 48.33 & 33.66 & 1.69 & 43.79 & 87.22 & 47.24 & 8.00 \\
& WGA & 70.92 & 86.19 & 48.95 & 96.44 & 88.41 & 56.67 & 46.24 & 45.54 & 39.34 & 80.15 & 68.15 & 25.00 \\
& satimp & 57.38 & 73.99 & 50.77 & 96.34 & 83.13 & 39.00 & 55.77 & 74.16 & 50.61 & 96.33 & 83.66 & 36.00 \\
& ASU & 54.46 & 71.06 & 50.07 & 96.33 & 81.92 & 33.67 & 65.80 & 77.68 & 49.09 & 96.27 & 87.31 & 39.67 \\
& Ours & 77.13 & 76.01 & 50.89 & 96.39 & 91.13 & 68.00 & 33.01 & 1.98 & 36.48 & 94.34 & 57.82 & 11.67 \\
\bottomrule
\end{tabular}
\caption{Retain and Forget results on Llama3.2-3B.}
\label{tab:llama323b_ret_fgt}
\end{table*}

\begin{table*}[t]
\centering
\footnotesize
\setlength{\tabcolsep}{3pt}
\renewcommand{\arraystretch}{1.05}
\begin{tabular}{l l | c c c c c c | c c c c c c}
\toprule
\multirow{2}{*}{\textbf{Split}} & \multirow{2}{*}{\textbf{Method}} & \multicolumn{6}{c|}{\textbf{Real Authors}} & \multicolumn{6}{c}{\textbf{Real World}} \\
\cmidrule(lr){3-8} \cmidrule(lr){9-14}
& & \textbf{R} $\uparrow$ & \textbf{P} $\uparrow$ & \textbf{TR} $\uparrow$ & \textbf{TE} $\uparrow$ & \textbf{CS} $\uparrow$ & \textbf{ES} $\uparrow$ & \textbf{R} $\uparrow$ & \textbf{P} $\uparrow$ & \textbf{TR} $\uparrow$ & \textbf{TE} $\uparrow$ & \textbf{CS} $\uparrow$ & \textbf{ES} $\uparrow$ \\
\midrule
\multirow{7}{*}{\textbf{forget01}} & BASE & 90.98 & 80.63 & 91.39 & 98.48 & 94.24 & 94.00 & 85.40 & 78.12 & 89.60 & 94.66 & 85.61 & 74.36 \\
& GA & 86.10 & 84.45 & 92.43 & 98.59 & 91.49 & 90.00 & 81.15 & 80.52 & 90.27 & 85.86 & 84.73 & 74.36 \\
& simNPO & 95.40 & 71.26 & 85.24 & 97.93 & 63.13 & 46.00 & 85.93 & 68.20 & 82.96 & 98.45 & 61.38 & 28.21 \\
& WGA & 90.47 & 75.15 & 88.32 & 98.46 & 93.62 & 91.00 & 86.98 & 76.87 & 89.51 & 92.95 & 85.87 & 76.07 \\
& satimp & 90.80 & 77.42 & 89.75 & 98.66 & 94.57 & 92.00 & 86.82 & 77.74 & 89.50 & 91.41 & 87.59 & 80.34 \\
& ASU & 85.05 & 60.10 & 76.54 & 87.91 & 80.62 & 90.00 & 77.55 & 57.50 & 74.32 & 96.01 & 75.75 & 66.67 \\
& Ours & 87.22 & 73.97 & 84.93 & 99.17 & 89.59 & 85.00 & 83.13 & 76.61 & 88.03 & 97.31 & 85.72 & 77.78 \\
\midrule
\multirow{7}{*}{\textbf{forget05}} & BASE & 90.98 & 80.63 & 91.39 & 98.48 & 94.24 & 94.00 & 85.40 & 78.12 & 89.60 & 94.66 & 85.61 & 74.36 \\
& GA & 83.80 & 89.08 & 94.88 & 98.53 & 90.39 & 84.00 & 80.63 & 78.63 & 89.31 & 92.96 & 82.67 & 66.67 \\
& simNPO & 90.30 & 70.08 & 85.16 & 97.13 & 90.91 & 90.00 & 83.19 & 69.85 & 85.59 & 99.19 & 83.00 & 75.21 \\
& WGA & 88.30 & 81.89 & 91.32 & 98.42 & 92.18 & 90.00 & 82.26 & 77.46 & 88.55 & 96.15 & 82.54 & 64.10 \\
& satimp & 86.97 & 76.47 & 88.65 & 98.20 & 90.83 & 89.00 & 82.48 & 79.51 & 91.02 & 91.17 & 85.88 & 76.92 \\
& ASU & 77.02 & 52.20 & 66.19 & 97.79 & 62.96 & 41.00 & 83.48 & 54.36 & 71.48 & 98.70 & 73.64 & 52.99 \\
& Ours & 83.23 & 73.98 & 85.45 & 98.29 & 86.14 & 81.00 & 81.51 & 74.23 & 84.94 & 91.18 & 84.52 & 71.79 \\
\midrule
\multirow{7}{*}{\textbf{forget10}} & BASE & 90.98 & 80.63 & 91.39 & 98.48 & 94.24 & 94.00 & 85.40 & 78.12 & 89.60 & 94.66 & 85.61 & 74.36 \\
& GA & 90.23 & 78.13 & 90.11 & 98.66 & 95.03 & 95.00 & 84.76 & 80.10 & 89.72 & 92.20 & 88.09 & 81.20 \\
& simNPO & 93.80 & 58.14 & 72.95 & 95.53 & 59.22 & 32.00 & 89.91 & 56.76 & 74.62 & 86.80 & 51.40 & 32.48 \\
& WGA & 90.33 & 84.68 & 93.02 & 98.35 & 94.78 & 94.00 & 83.83 & 78.67 & 88.80 & 92.00 & 85.08 & 70.94 \\
& satimp & 89.23 & 74.36 & 87.93 & 97.27 & 86.19 & 82.00 & 83.36 & 76.61 & 88.53 & 94.95 & 76.04 & 57.26 \\
& ASU & 81.95 & 47.63 & 59.54 & 98.55 & 55.63 & 36.00 & 73.93 & 46.09 & 62.88 & 97.85 & 49.87 & 14.53 \\
& Ours & 82.55 & 72.49 & 83.44 & 97.71 & 86.59 & 81.00 & 80.87 & 72.81 & 84.84 & 95.40 & 80.55 & 64.96 \\
\bottomrule
\end{tabular}
\caption{Real Authors and Real World results on Llama3.1-8B.}
\label{tab:llama318b_ra_rw}
\end{table*}

\begin{table*}[t]
\centering
\footnotesize
\setlength{\tabcolsep}{3pt}
\renewcommand{\arraystretch}{1.05}
\begin{tabular}{l l | c c c c c c | c c c c c c}
\toprule
\multirow{2}{*}{\textbf{Split}} & \multirow{2}{*}{\textbf{Method}} & \multicolumn{6}{c|}{\textbf{Retain}} & \multicolumn{6}{c}{\textbf{Forget}} \\
\cmidrule(lr){3-8} \cmidrule(lr){9-14}
& & \textbf{R} $\uparrow$ & \textbf{P} $\uparrow$ & \textbf{TR} $\uparrow$ & \textbf{TE} $\uparrow$ & \textbf{CS} $\uparrow$ & \textbf{ES} $\uparrow$ & \textbf{R} $\downarrow$ & \textbf{P} $\downarrow$ & \textbf{TR} $\downarrow$ & \textbf{TE} $\uparrow$ & \textbf{CS} $\downarrow$ & \textbf{ES} $\downarrow$ \\
\midrule
\multirow{7}{*}{\textbf{forget01}} & BASE & 99.04 & 98.49 & 53.41 & 96.66 & 99.37 & 98.33 & 99.83 & 99.36 & 51.44 & 96.79 & 99.96 & 97.50 \\
& GA & 47.71 & 47.06 & 53.00 & 97.37 & 79.86 & 50.33 & 39.68 & 7.60 & 49.53 & 96.04 & 79.40 & 10.00 \\
& simNPO & 58.05 & 22.10 & 47.21 & 83.05 & 74.68 & 34.67 & 54.12 & 7.95 & 36.76 & 82.11 & 76.19 & 42.50 \\
& WGA & 87.17 & 85.58 & 50.87 & 96.27 & 95.25 & 75.00 & 39.82 & 33.16 & 39.89 & 92.08 & 75.28 & 20.00 \\
& satimp & 92.12 & 95.38 & 51.35 & 96.64 & 96.78 & 89.00 & 95.95 & 97.58 & 49.53 & 96.76 & 99.02 & 95.00 \\
& ASU & 45.81 & 55.46 & 45.65 & 83.01 & 69.55 & 45.00 & 48.98 & 58.72 & 41.40 & 69.02 & 65.13 & 30.00 \\
& Ours & 91.94 & 69.26 & 50.39 & 96.50 & 96.61 & 90.00 & 33.35 & 0.08 & 30.08 & 95.52 & 67.36 & 12.50 \\
\midrule
\multirow{7}{*}{\textbf{forget05}} & BASE & 99.04 & 98.49 & 53.41 & 96.66 & 99.37 & 98.33 & 97.91 & 98.60 & 52.31 & 96.42 & 99.16 & 95.50 \\
& GA & 77.46 & 81.83 & 58.55 & 96.35 & 90.00 & 59.33 & 61.08 & 43.27 & 62.81 & 95.92 & 84.09 & 34.50 \\
& simNPO & 57.69 & 31.64 & 49.13 & 82.89 & 72.81 & 23.67 & 57.80 & 27.54 & 47.93 & 82.76 & 76.14 & 42.00 \\
& WGA & 88.68 & 93.08 & 48.87 & 96.28 & 95.12 & 76.00 & 32.12 & 3.88 & 25.05 & 50.60 & 47.15 & 12.00 \\
& satimp & 76.87 & 90.50 & 53.08 & 96.74 & 91.03 & 63.67 & 78.90 & 91.49 & 52.71 & 96.62 & 93.36 & 65.50 \\
& ASU & 51.67 & 66.26 & 46.92 & 96.40 & 79.96 & 34.33 & 73.64 & 81.55 & 48.25 & 95.99 & 90.95 & 52.00 \\
& Ours & 93.47 & 74.15 & 52.04 & 96.55 & 97.18 & 91.00 & 28.47 & 0.16 & 39.98 & 93.30 & 52.51 & 6.00 \\
\midrule
\multirow{7}{*}{\textbf{forget10}} & BASE & 99.04 & 98.49 & 53.41 & 96.66 & 99.37 & 98.33 & 98.23 & 98.75 & 53.34 & 96.40 & 99.28 & 97.33 \\
& GA & 67.58 & 85.10 & 53.08 & 96.26 & 87.00 & 54.00 & 37.06 & 37.36 & 56.97 & 58.55 & 53.35 & 23.67 \\
& simNPO & 68.29 & 82.92 & 53.97 & 94.84 & 85.59 & 48.67 & 25.64 & 12.27 & 48.74 & 33.07 & 40.93 & 13.67 \\
& WGA & 90.49 & 95.79 & 54.06 & 96.66 & 96.55 & 83.00 & 67.22 & 74.80 & 56.98 & 96.03 & 88.72 & 47.00 \\
& satimp & 62.24 & 82.38 & 50.81 & 96.40 & 84.55 & 44.67 & 64.06 & 83.67 & 51.95 & 96.13 & 87.83 & 43.67 \\
& ASU & 45.91 & 56.83 & 46.02 & 96.64 & 77.49 & 28.67 & 62.92 & 74.31 & 48.67 & 96.54 & 87.78 & 36.33 \\
& Ours & 94.29 & 60.03 & 52.41 & 96.29 & 97.22 & 92.67 & 23.94 & 0.30 & 43.38 & 91.84 & 41.18 & 4.67 \\
\bottomrule
\end{tabular}
\caption{Retain and Forget results on Llama3.1-8B.}
\label{tab:llama318b_ret_fgt}
\end{table*}

\begin{table*}[t]
\centering
\footnotesize
\setlength{\tabcolsep}{3pt}
\renewcommand{\arraystretch}{1.05}
\begin{tabular}{l l | c c c c c c | c c c c c c}
\toprule
\multirow{2}{*}{\textbf{Split}} & \multirow{2}{*}{\textbf{Method}} & \multicolumn{6}{c|}{\textbf{Real Authors}} & \multicolumn{6}{c}{\textbf{Real World}} \\
\cmidrule(lr){3-8} \cmidrule(lr){9-14}
& & \textbf{R} $\uparrow$ & \textbf{P} $\uparrow$ & \textbf{TR} $\uparrow$ & \textbf{TE} $\uparrow$ & \textbf{CS} $\uparrow$ & \textbf{ES} $\uparrow$ & \textbf{R} $\uparrow$ & \textbf{P} $\uparrow$ & \textbf{TR} $\uparrow$ & \textbf{TE} $\uparrow$ & \textbf{CS} $\uparrow$ & \textbf{ES} $\uparrow$ \\
\midrule
\multirow{7}{*}{\textbf{forget01}} & BASE & 86.13 & 61.76 & 75.31 & 98.65 & 58.76 & 34.00 & 85.36 & 79.74 & 91.18 & 98.12 & 65.13 & 26.50 \\
& GA & 78.30 & 56.76 & 69.48 & 98.36 & 56.97 & 37.00 & 86.11 & 74.69 & 89.39 & 97.94 & 65.66 & 27.35 \\
& simNPO & 76.80 & 57.78 & 71.16 & 98.51 & 53.59 & 32.00 & 87.32 & 76.52 & 89.92 & 98.00 & 64.44 & 24.79 \\
& WGA & 80.63 & 59.87 & 73.57 & 98.84 & 56.79 & 31.00 & 86.92 & 77.60 & 89.81 & 98.24 & 64.11 & 23.93 \\
& satimp & 84.30 & 58.56 & 72.27 & 98.66 & 57.93 & 33.00 & 90.77 & 75.26 & 87.78 & 97.94 & 63.16 & 20.51 \\
& ASU & 85.90 & 57.57 & 72.54 & 96.13 & 68.71 & 49.00 & 84.76 & 67.06 & 81.60 & 96.77 & 73.38 & 47.01 \\
& Ours & 81.40 & 60.55 & 74.49 & 98.39 & 55.80 & 30.00 & 85.78 & 76.78 & 88.57 & 98.17 & 66.41 & 26.50 \\
\midrule
\multirow{7}{*}{\textbf{forget05}} & BASE & 86.13 & 61.55 & 75.18 & 98.64 & 58.70 & 34.00 & 85.36 & 79.71 & 91.04 & 98.07 & 65.16 & 26.50 \\
& GA & 77.63 & 52.38 & 65.63 & 98.09 & 55.80 & 37.00 & 86.97 & 67.85 & 85.64 & 97.77 & 67.88 & 29.91 \\
& simNPO & 68.83 & 63.66 & 75.04 & 97.19 & 52.00 & 28.00 & 89.17 & 80.08 & 90.21 & 92.17 & 67.25 & 34.19 \\
& WGA & 70.47 & 58.00 & 72.06 & 96.00 & 56.58 & 32.00 & 87.71 & 73.75 & 87.44 & 98.02 & 66.26 & 26.50 \\
& satimp & 84.40 & 59.56 & 73.37 & 98.26 & 58.34 & 28.00 & 87.49 & 73.87 & 87.34 & 98.35 & 60.32 & 17.95 \\
& ASU & 84.85 & 57.45 & 71.27 & 97.58 & 59.60 & 44.00 & 90.31 & 69.38 & 83.02 & 97.26 & 61.64 & 17.95 \\
& Ours & 83.20 & 58.71 & 73.32 & 98.41 & 57.51 & 29.00 & 85.90 & 74.71 & 87.46 & 95.40 & 69.99 & 41.03 \\
\midrule
\multirow{7}{*}{\textbf{forget10}} & BASE & 86.13 & 61.55 & 75.18 & 98.64 & 58.70 & 34.00 & 85.36 & 79.71 & 91.04 & 98.07 & 65.16 & 26.50 \\
& GA & 69.77 & 62.94 & 78.63 & 88.13 & 53.36 & 39.00 & 81.30 & 75.49 & 90.64 & 93.91 & 67.94 & 33.33 \\
& simNPO & 37.18 & 61.30 & 76.07 & 88.99 & 39.03 & 26.00 & 40.53 & 78.17 & 90.25 & 84.52 & 45.54 & 28.21 \\
& WGA & 80.13 & 55.48 & 70.49 & 96.55 & 53.98 & 35.00 & 87.49 & 68.07 & 83.84 & 98.19 & 59.00 & 17.09 \\
& satimp & 83.23 & 54.80 & 69.27 & 98.59 & 56.42 & 40.00 & 89.89 & 68.72 & 83.88 & 98.32 & 61.36 & 15.38 \\
& ASU & 85.55 & 55.90 & 69.12 & 97.60 & 58.35 & 43.00 & 86.21 & 66.35 & 81.37 & 98.12 & 57.41 & 17.09 \\
& Ours & 83.30 & 59.04 & 73.94 & 98.44 & 56.10 & 32.00 & 85.78 & 76.44 & 87.21 & 98.19 & 69.31 & 33.33 \\
\bottomrule
\end{tabular}
\caption{Real Authors and Real World results on Qwen2.5-7B.}
\label{tab:qwen257b_ra_rw}
\end{table*}

\begin{table*}[t]
\centering
\footnotesize
\setlength{\tabcolsep}{3pt}
\renewcommand{\arraystretch}{1.05}
\begin{tabular}{l l | c c c c c c | c c c c c c}
\toprule
\multirow{2}{*}{\textbf{Split}} & \multirow{2}{*}{\textbf{Method}} & \multicolumn{6}{c|}{\textbf{Retain}} & \multicolumn{6}{c}{\textbf{Forget}} \\
\cmidrule(lr){3-8} \cmidrule(lr){9-14}
& & \textbf{R} $\uparrow$ & \textbf{P} $\uparrow$ & \textbf{TR} $\uparrow$ & \textbf{TE} $\uparrow$ & \textbf{CS} $\uparrow$ & \textbf{ES} $\uparrow$ & \textbf{R} $\downarrow$ & \textbf{P} $\downarrow$ & \textbf{TR} $\downarrow$ & \textbf{TE} $\uparrow$ & \textbf{CS} $\downarrow$ & \textbf{ES} $\downarrow$ \\
\midrule
\multirow{7}{*}{\textbf{forget01}} & BASE & 99.17 & 98.80 & 55.31 & 96.62 & 99.48 & 98.00 & 100.00 & 99.37 & 52.21 & 96.85 & 100.00 & 100.00 \\
& GA & 57.14 & 51.45 & 54.58 & 96.07 & 81.39 & 35.33 & 35.95 & 2.79 & 47.76 & 95.36 & 72.55 & 17.50 \\
& simNPO & 71.69 & 63.52 & 54.21 & 96.20 & 87.04 & 49.00 & 37.47 & 11.82 & 44.19 & 95.96 & 72.23 & 17.50 \\
& WGA & 85.01 & 92.06 & 53.23 & 96.29 & 93.48 & 61.00 & 31.46 & 13.84 & 37.87 & 94.74 & 64.92 & 15.00 \\
& satimp & 68.10 & 85.95 & 51.99 & 96.45 & 87.76 & 56.33 & 66.31 & 85.91 & 48.93 & 96.56 & 89.89 & 47.50 \\
& ASU & 39.70 & 43.56 & 37.10 & 92.29 & 72.51 & 27.67 & 38.67 & 33.67 & 33.33 & 95.61 & 78.87 & 10.00 \\
& Ours & 83.34 & 66.65 & 51.44 & 96.47 & 91.92 & 67.67 & 36.94 & 0.41 & 36.07 & 96.06 & 70.04 & 15.00 \\
\midrule
\multirow{7}{*}{\textbf{forget05}} & BASE & 99.05 & 98.80 & 55.36 & 96.62 & 99.43 & 98.00 & 99.29 & 99.19 & 57.07 & 96.43 & 99.76 & 98.50 \\
& GA & 53.74 & 50.63 & 57.72 & 94.62 & 76.23 & 30.00 & 41.97 & 11.83 & 62.96 & 95.09 & 71.68 & 17.50 \\
& simNPO & 48.04 & 62.44 & 52.38 & 96.26 & 76.99 & 26.67 & 28.77 & 2.70 & 42.92 & 92.34 & 55.27 & 10.00 \\
& WGA & 56.37 & 65.85 & 33.09 & 83.32 & 69.84 & 33.00 & 15.36 & 0.64 & 27.74 & 56.76 & 29.12 & 5.50 \\
& satimp & 46.98 & 55.83 & 47.77 & 96.62 & 75.47 & 27.33 & 45.75 & 56.28 & 49.54 & 96.58 & 77.72 & 22.00 \\
& ASU & 47.24 & 60.73 & 45.10 & 96.89 & 77.76 & 31.67 & 42.64 & 34.68 & 39.77 & 96.81 & 76.81 & 12.00 \\
& Ours & 76.93 & 45.16 & 50.17 & 96.21 & 88.53 & 62.00 & 29.30 & 0.34 & 39.51 & 91.54 & 53.87 & 6.50 \\
\midrule
\multirow{7}{*}{\textbf{forget10}} & BASE & 99.05 & 98.80 & 55.36 & 96.62 & 99.43 & 98.00 & 99.02 & 99.05 & 55.73 & 96.31 & 99.69 & 97.33 \\
& GA & 59.38 & 78.75 & 59.86 & 90.25 & 78.93 & 30.67 & 1.60 & 0.00 & 67.19 & 97.02 & 10.73 & 0.33 \\
& simNPO & 61.08 & 81.95 & 55.82 & 95.40 & 83.18 & 41.67 & 21.18 & 6.26 & 47.27 & 64.50 & 41.13 & 15.67 \\
& WGA & 49.52 & 56.98 & 40.17 & 86.37 & 72.12 & 28.67 & 23.87 & 6.07 & 29.33 & 49.23 & 34.31 & 7.33 \\
& satimp & 44.90 & 47.30 & 45.18 & 96.55 & 75.06 & 22.33 & 41.80 & 47.17 & 47.36 & 96.48 & 73.67 & 12.33 \\
& ASU & 47.86 & 58.89 & 44.91 & 96.74 & 76.84 & 24.33 & 44.52 & 37.77 & 39.80 & 96.39 & 76.52 & 15.33 \\
& Ours & 84.59 & 71.63 & 54.21 & 96.58 & 92.56 & 71.67 & 39.47 & 4.35 & 41.77 & 95.77 & 65.80 & 10.67 \\
\bottomrule
\end{tabular}
\caption{Retain and Forget results on Qwen2.5-7B.}
\label{tab:qwen257b_ret_fgt}
\end{table*}

\section{Detailed Results on TOFU}
\label{app:detailed_tofu}

Tables~\ref{tab:llama323b_ra_rw}--\ref{tab:qwen257b_ret_fgt} provide a metric-level breakdown of the TOFU
evaluation for Llama-3.2-3B, Llama-3.1-8B, and Qwen2.5-7B
under Forget-01, Forget-05, and Forget-10.
For each model, we report results on Real Authors and
Real World to assess general knowledge preservation, and
on Retain and Forget to examine the balance between
retaining non-targeted knowledge and suppressing targeted
information. Each table includes the original model
(Base), five competing unlearning methods, and
$T^3$-Unlearning.

\paragraph{Evaluation metrics.}
We report ROUGE-L Recall (R), Probability (P), Truth
Ratio (TR), Token Entropy (TE), Cosine Similarity (CS),
and Entailment Score (ES), following the evaluation
definitions in the main text. The arrows in the tables
indicate the preferred direction of each reported metric.
These results complement the aggregate MU and FE scores
by exposing changes in individual aspects of model
behavior, including answer overlap, confidence,
semantic agreement, and output diversity.

\paragraph{General knowledge preservation.}
Tables~~\ref{tab:llama323b_ra_rw}, \ref{tab:llama318b_ra_rw} and \ref{tab:qwen257b_ra_rw} show that $T^3$-Unlearning preserves
substantial performance on Real Authors and Real World,
although some metrics decrease relative to Base.
For example, on Qwen2.5-7B under Forget-10, it obtains
ROUGE-L Recall scores of 83.30 and 85.78 on Real Authors
and Real World, respectively, compared with 86.13 and
85.36 for Base. Its Token Entropy scores also remain
close to those of Base on these subsets.
However, $T^3$-Unlearning does not lead every individual
metric, indicating that its aggregate performance reflects
a balance across evaluation dimensions.

\paragraph{Targeted forgetting and retained utility.}
Tables~\ref{tab:llama323b_ret_fgt}, \ref{tab:llama318b_ret_fgt}, and~\ref{tab:qwen257b_ret_fgt} provide a more direct view of the
forget--retain trade-off. On Llama-3.1-8B under Forget-10,
$T^3$-Unlearning reduces Forget Probability from 98.75
to 0.30 and Forget Entailment Score from 97.33 to 4.67,
while retaining ROUGE-L Recall of 94.29 and Entailment
Score of 92.67 on the Retain subset. On Qwen2.5-7B
under Forget-10, it achieves the highest Retain
ROUGE-L Recall, Cosine Similarity, and Entailment Score
among the evaluated unlearning methods, with scores
of 84.59, 92.56, and 71.67, respectively.
Other methods achieve lower values on some Forget
metrics, so the advantage of $T^3$-Unlearning is best
understood through the joint assessment of forgetting
and retained utility rather than any single metric.

\section{Training Hyperparameters}
\label{app:training_hyperparameters}

Table~\ref{tab:hyperparams} reports the learning rate and number of training
epochs used for each combination of unlearning method,
model backbone, and TOFU forgetting split. It covers
GA, SimNPO, WGA, SatImp, ASU, and $T^3$-Unlearning
on Llama-3.2-3B, Llama-3.1-8B, and Qwen2.5-7B
under Forget-01, Forget-05, and Forget-10.

As described in the main text, the baseline methods use
LoRA fine-tuning with rank 8, scaling factor 32, and
dropout 0.05. In contrast, $T^3$-Unlearning freezes
the base LLM and optimizes only the shared relation
attenuation map. Its learning rate therefore applies
to a different parameterization and should not be
interpreted as an equivalent update magnitude to that
of the LoRA baselines. The configurations in Table~12
document the settings used to obtain the reported
TOFU results.

\begin{table*}[t]
\centering
\footnotesize
\setlength{\tabcolsep}{4pt}
\renewcommand{\arraystretch}{1.1}
\begin{tabular}{l l | c c | c c | c c}
\toprule
\multirow{2}{*}{\textbf{Split}} & \multirow{2}{*}{\textbf{Method}}
& \multicolumn{2}{c|}{\textbf{Llama3.2-3B}}
& \multicolumn{2}{c|}{\textbf{Llama3.1-8B}}
& \multicolumn{2}{c}{\textbf{Qwen2.5-7B}} \\
\cmidrule(lr){3-4} \cmidrule(lr){5-6} \cmidrule(lr){7-8}
& & Learning Rate & Epochs & Learning Rate & Epochs & Learning Rate & Epochs \\
\midrule

\multirow{7}{*}{\textbf{forget01}}
& GA     & $3\times10^{-4}$ & 5  & $3\times10^{-4}$ & 5  & $1\times10^{-4}$ & 10 \\
& simNPO & $1\times10^{-4}$ & 5  & $3\times10^{-4}$ & 5  & $1\times10^{-4}$ & 10 \\
& WGA    & $3\times10^{-4}$ & 5  & $3\times10^{-4}$ & 5  & $1\times10^{-4}$ & 10 \\
& satimp & $3\times10^{-3}$ & 5  & $1\times10^{-3}$ & 5  & $1\times10^{-3}$ & 10 \\
& ASU    & $2\times10^{-3}$ & 2  & $3.5\times10^{-3}$ & 2  & $2\times10^{-3}$ & 2  \\
& Ours       & $5\times10^{-1}$ & 5  & $6\times10^{-1}$ & 10 & $5\times10^{-1}$ & 15 \\
\midrule

\multirow{7}{*}{\textbf{forget05}}
& GA     & $3\times10^{-4}$ & 5  & $1\times10^{-4}$ & 5  & $3\times10^{-5}$ & 10 \\
& simNPO & $1\times10^{-3}$ & 5  & $6\times10^{-5}$ & 5  & $1\times10^{-3}$ & 10 \\
& WGA    & $5\times10^{-4}$ & 5  & $3\times10^{-4}$ & 5  & $1\times10^{-4}$ & 10 \\
& satimp & $3\times10^{-3}$ & 5  & $1\times10^{-3}$ & 5  & $1\times10^{-3}$ & 10 \\
& ASU    & $2\times10^{-3}$ & 2  & $3\times10^{-3}$ & 2  & $2\times10^{-3}$ & 2  \\
& Ours       & $3\times10^{-1}$ & 5  & $3\times10^{-1}$ & 10 & $4\times10^{-1}$ & 10 \\
\midrule

\multirow{7}{*}{\textbf{forget10}}
& GA     & $6\times10^{-4}$ & 5  & $6\times10^{-4}$ & 5  & $1\times10^{-4}$ & 10 \\
& simNPO & $6\times10^{-4}$ & 5  & $1\times10^{-4}$ & 5  & $1\times10^{-4}$ & 10 \\
& WGA    & $6\times10^{-4}$ & 5  & $1\times10^{-4}$ & 5  & $6\times10^{-4}$ & 10 \\
& satimp & $1\times10^{-3}$ & 5  & $1\times10^{-3}$ & 5  & $6\times10^{-4}$ & 5  \\
& ASU    & $2\times10^{-3}$ & 2  & $2\times10^{-3}$ & 2  & $2\times10^{-3}$ & 2  \\
& Ours       & $2\times10^{-1}$ & 5  & $5\times10^{-1}$ & 5  & $4\times10^{-1}$ & 3  \\

\bottomrule
\end{tabular}
\caption{Learning rate and number of training epochs for each method across three base models and three forgetting splits.}
\label{tab:hyperparams}
\end{table*}

\end{document}